\documentclass[11pt]{article}
\usepackage[final]{acl}
\usepackage{comment}
\usepackage{times}
\usepackage{latexsym}
\usepackage[T1]{fontenc}
\usepackage[utf8]{inputenc}
\usepackage{microtype}
\usepackage{inconsolata}
\usepackage{graphicx}
\usepackage{tcolorbox,xcolor,booktabs}
\tcbuselibrary{skins,breakable}
\usepackage{booktabs}
\usepackage{listings}

\lstdefinestyle{prompt}{
  basicstyle=\ttfamily\footnotesize,
  breaklines=true,
  breakatwhitespace=true,
  breakindent=0pt,
  columns=fullflexible,
  keepspaces=true,
  showstringspaces=false,
  frame=single,
  framerule=0.3pt,
  framesep=4pt,
  xleftmargin=0pt,
  xrightmargin=0pt,
  belowskip=4pt,
  aboveskip=2pt,
}
\usepackage{multirow}
\usepackage{pifont}
\newcommand{\cmark}{\ding{51}}
\newcommand{\xmark}{\ding{55}}
\usepackage{arydshln}
\usepackage{amsmath}
\usepackage{subcaption}
\usepackage{arydshln}
\usepackage{multirow}
\usepackage{xcolor}
\newcommand{\gain}[1]{\textcolor{teal}{\scriptsize\textbf{#1}}}
\usepackage{rotating}
\definecolor{gaincolor}{RGB}{0,150,80}
\definecolor{dropcolor}{RGB}{200,30,30}
\definecolor{neutralcolor}{RGB}{120,120,120}

\newcommand{\rparagraph}[1]{\vspace{1.4mm}\noindent\textbf{#1}}

\newcommand{\sparagraph}[1]{\vspace{0.0mm}\noindent\textbf{#1}}

\definecolor{boxbg}{HTML}{F4F7FB}
\definecolor{boxtitle}{HTML}{2C4770}
\definecolor{boxrule}{HTML}{9BAFC8}
\definecolor{prompttext}{HTML}{1A1A2E}
 
\tcbset{
  promptbox/.style={
    breakable,
    enhanced,
    colback=boxbg,
    colframe=boxrule,
    coltitle=white,
    fonttitle=\bfseries\small,
    attach boxed title to top left={yshift=-2mm, xshift=4mm},
    boxed title style={colback=boxtitle, colframe=boxtitle,
                       sharp corners, arc=1pt},
    arc=3pt,
    left=6pt, right=6pt, top=10pt, bottom=6pt,
    fontupper=\ttfamily\footnotesize\color{prompttext},
  }
}
\definecolor{loccolor}{RGB}{0, 102, 204} 
\definecolor{outcolor}{RGB}{120, 120, 120} 

\usepackage[table]{xcolor}
\definecolor{seqcls}{RGB}{180, 220, 190}    
\definecolor{tokcls}{RGB}{210, 225, 245}    
\definecolor{highres}{RGB}{180, 220, 190}   
\definecolor{midres}{RGB}{220, 195, 235}    
\definecolor{lowres}{RGB}{210, 225, 245}    

\title{Diversify and Translate: On Synthetic Data Generation \\ for Low-Resource Languages}

\author{ Sukannya Purkayastha, Goran Glava\v{s} \\
         Center for Artificial Intelligence and Data Science (CAIDAS), \\
University of Würzburg, Germany \\
\texttt{\{firstname\}.\{lastname\}@uni-wuerzburg.de}}%

\begin{document}
\maketitle

\begin{abstract}
Multilingual LLMs have expanded the reach of useful language technology to hundreds of languages
but their effectiveness remains largely defined by the availability of language- and task-specific training data.
Addressing training data disparities, a body of recent work utilizes frontier multilingual LLMs (\textit{teachers}) as generators of synthetic data for language- and task-specific fine-tuning of smaller models (\textit{students}). 
However, existing investigations remain limited to high-resource target languages and sequence-level tasks. 
In this work, we fill these gaps and more: we introduce novel strategies for multilingual synthetic data generation, combining (i) diversity-based instance selection with (ii) translation-based cross-lingual transfer. 
We demonstrate the effectiveness of these strategies on a broad test suite covering (a) both sequence- and token-classification, (b) autoregressive and bidirectional student models, and (c) 17 typologically diverse languages, including truly low-resource ones.   
Our diversity-based selection boosts students' sequence classification performance by up to 15.9 pp for the least-resourced languages, nearly matching their respective performance with gold training data; machine-translating diversified English instances into target languages brings additional substantial gains (upto 5 pp), with the combined pipeline nearly matching performance with the gold training data. 
Finally, we show that while few-shot synthesis (i.e., providing in-context exemplars during generation) improves in-domain performance, it dramatically deteriorates out-of-domain generalization (up to 17 pp) of zero-shot synthesis (i.e., generation based on task description alone). 
\end{abstract}

\section{Introduction}

\begin{figure}
    \centering
    \includegraphics[width=0.9\linewidth]{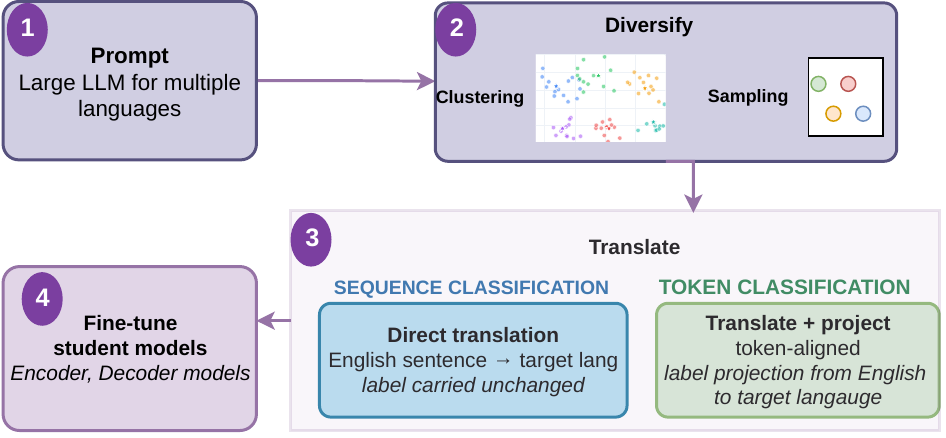}
    \caption{Our multilingual data synthesis pipeline}
    \label{fig:pipeline}
    \vspace{-0.5em}
\end{figure}

Multilingual language technology has advanced rapidly in recent years~\cite{QIN2025101118, salamanca2026tiny, huang2026survey}, but with uneven performance gains across languages~(\textit{`performance gap'}): under-represented languages lag even more behind, and this further widens the already very wide \textit{`digital language divide'}~\cite{pava2025mind, lynch2025ai, nagar2025breakinglanguagebarriersequitable}.
The primary driver of this disparity is the \textit{`resourcedness gap'}, i.e., the scarcity of digital resources for the vast majority of world languages \cite{pava2025mind}. 
The data available for low-resource languages suffer from two key limitations. First, and more obvious, is the \textit{`quantity gap'}, the small volume of both raw (unlabeled) text and task-specific (labeled) data. Second, 
existing resources are largely confined to narrow domains (e.g., Wikipedia articles), exhibiting limited diversity and thus a \textit{`quality gap'}.

With the advent of (multilingual) large language models (LLMs), earlier work attempted to bridge the \textit{`performance gap'} via simple language- and task-specific zero- or few-shot (in-context) prompting \cite{lai-etal-2023-chatgpt, huang-etal-2023-languages}. 
However, more recent work has demonstrated that fine-tuning smaller task-specific models often outperforms inference with generalist LLMs, while also being more practical for deployment~\cite{whitehouse-etal-2023-llm, anikina-etal-2025-rigorous, pecher-etal-2026-better}. Yet, developing useful language- and task-specific models remains contingent on the availability of high-quality training data, which brings us back to the \textit{`resourcedness gap'}. 

Consequently, several more recent works leverage frontier LLMs for multilingual synthetic data generation (i.e., as \textit{teachers}) and train smaller \textit{student} models on generated language- and task-specific data~\cite{whitehouse-etal-2023-llm, anikina-etal-2025-rigorous, cegin2026wantbettersyntheticdata, miranda2026polyglotteachersevaluatinglanguage}. We note, however, that this body of work largely targeted the easiest setups. First, most studies focus on \underline{high-resource languages} (other than English), well represented in LLMs' pre-training distributions. 
Second, the primary focus has been on \underline{sequence-level} tasks, which are computationally easier to model than token classification tasks. The latter is inherently more challenging due to the need to model label dependencies~\cite{lample-etal-2016-neural} and detect boundaries~\cite{tan2020boundary}. 
Finally, existing work guides the synthetic data generation via ground-truth \underline{few-shot in-context exemplars}, sampled from evaluation datasets. This steers the model towards the specific label spaces and formats, resulting in synthetic data that closely resembles the ground truth exemplars~\cite{long2024does}.

In this work, in contrast, we search for \textit{universally useful} strategies for high-quality language- and task-specific data synthesis, applicable to (i) both sequence- and token-level tasks in (ii) low-resource languages, (iii) without the need for (language- and task-specific) exemplars. We introduce a novel \textit{diversify-then-translate} strategy that marries diversity-based selection of instances synthesized in English with translation-based cross-lingual transfer. Our extensive experiments---encompassing three different multilingual frontier LLMs as generators, bidirectional and autoregressive students, a suite of four sequence- and token-level tasks (two of each), and 17 typologically diverse languages (9 low-resource)---demonstrate the effectiveness of both diversification of synthesized instances (regardless of the language) and synthesis in English coupled with translation (vs. direct synthesis in the target language). 
%
%
Concretely, 
selecting diverse target-language examples from the generated synthetic data yields gains of up to 15.9 points for lowest-resource languages on sequence classification and 12.6 points on token classification, with consistent gains of 2--5 points across token-level tasks. Translating diversified English instances into low-resource languages brings additional gains of up to 9.2 points on token classification tasks. 
Finally, we examine the role of in-context exemplars for data generation in an out-of-domain transfer scenario, finding that zero-shot prompting outperforms few-shot exemplar-based generation by upto 17 points on unseen domains, confirming that exemplar-guided generation overfits to seen domains~\cite{hosseini-etal-2024-synthetic}.

\rparagraph{Contributions.} Our contributions are threefold: \textbf{(1)} We demonstrate that diversity-based selection of zero-shot synthetic instances brings significant gains for lowest-resource languages across both sequence- and token-level tasks; \textbf{(2)} We show that translating diversified English synthetic instances into low-resource languages leads to further gains and acts as an effective tool to obtain better downstream performance; \textbf{(3)} We compare generation with in-context exemplars versus zero-shot prompting on out-of-domain generalization, revealing that few-shot exemplars constrain synthetic data to seen domains, with respective students severely underperforming in downstream domain transfer.





\section{Multilingual Synthesis}
\label{sec:multi_synth} 

Existing work on multilingual synthesis~\cite{whitehouse-etal-2023-llm, anikina-etal-2025-rigorous} adopts the most straightforward strategy: they directly prompt a frontier multilingual LLM to generate task-specific target-language instances (with or without in-context exemplars) and then in-language fine-tune small student models on the synthesized data. 
%
In this work, we combine two new strategies. First, observing repetitive patterns between generated instances, we build a diversified sample from the generated candidate pool for student fine-tuning. Second, observing poor generation quality for low-resource languages, we synthesize (and diversify) English instances, given the inherently higher quality of English data~\cite{pmlr-v273-berman25a}, and then machine-translate those into the target language for student fine-tuning
Our full pipeline couples these three steps (synthesis, diversification, and translation) with in-language fine-tuning of the student models on resulting data, as illustrated in Figure~\ref{fig:pipeline}.     

\rparagraph{Prompting.} Much like prior work~\cite{whitehouse-etal-2023-llm, anikina-etal-2025-rigorous}, we first prompt frontier multilingual LLMs to generate $N$ language- and task-specific instances: we do so via \textit{zero-shot} inference, i.e., without providing any in-context exemplars, aiming to circumvent lexical anchoring~\cite{cegin2026wantbettersyntheticdata}. 
For each language $l \in \mathcal{L}$ (where $\mathcal{L}$ denotes the set of our evaluation languages), we prompt the models with a task description in two distinct ways following \citet{marchisio-etal-2024-understanding}: \textbf{(i) Monolingual generation}: the model is instructed in language $l$ to generate data in the same language $l$; \textbf{(ii) Cross-lingual generation}: model prompted in language $l'$ to generate data in language $l$; 
we set $l'$ to English. 
Instances that do not conform to the specified task format are discarded, and we continue generating until we collect $N$ instances.

\rparagraph{Diversification.} Given $N$ generated samples, we next select a subset of $n$ mutually diverse instances. We embed each instance with a multilingual encoder~\citep{zhang2026mlembed} and cluster them via an unsupervised clustering algorithm~\citep{1056489}. In sequence classification tasks, we independently cluster and sample for each label; for token classification, clustering is performed at the instance level (i.e., flat on all instances).  
We first select the most central instance from each cluster (one with the smallest sum of Euclidean distance to all other cluster instances); after that, we randomly sample an equal number of instances from each cluster, until the budget of $n$ is exhausted: random within-cluster sampling ensures representative coverage of different semantic regions within clusters, 
Following ~\citet{chen-etal-2024-unveiling-flaws}, we discard instances that are too dissimilar to cluster centroids, noticing that they are largely malformed generations that would introduce noise into the training data. 

\rparagraph{Translation.} Given the inherently higher quality of English synthetic data data~\cite{pmlr-v273-berman25a}, we ask the following question: can translating synthetic (diversified) English data into the target language with a dedicated MT model be better than directly generating target-language data? 
To test this, we translate $n$ diverse English samples into the target language and fine-tune the student models on the translated target-language data. This represents a common cross-lingual transfer strategy known as 
``Translate-Train''~\cite{ebrahimi-etal-2022-americasnli,artetxe2023revisiting,ebing2024translate}. 
This is trivial for sequence classification tasks because of sequence-scope labels: we just translate each instance with an MT model~\cite{nllbteam2022languageleftbehindscaling}. 
For token classification, Translate-Train hinges on label projection, i.e., aligning token spans between the original English instance and the target-language translation.  
We perform label projection for token-level tasks using a state-of-the-art multilingual word alignment approach of \citet{ebing-etal-2025-transalign} (see the original work for more details).

\noindent 

\section{Evaluation} \label{sec:experiments}
\begin{table}[t]
\centering
\resizebox{\linewidth}{!}{
\begin{tabular}{llll cccc}
\toprule
\textbf{Langs.} & \textbf{ISO.} & \textbf{Res.} & \textbf{\#Wiki.}
& \textbf{SIB200} & \textbf{NER} & \textbf{Taxi1500} & \textbf{MASSIVE} \\
\midrule

\rowcolor[gray]{0.92} Amharic     & am & T2 & 15.7K  & \xmark & \xmark & \xmark & \cmark \\ \cmidrule{1-8}
\rowcolor[gray]{0.78} Arabic      & ar & T5 & 1.33M  & \cmark & \cmark & \cmark & \xmark \\ \cmidrule{1-8}
\rowcolor[gray]{0.88} Azerbaijani & az & T1 & 217K   & \xmark & \xmark & \xmark & \cmark \\ \cmidrule{1-8}
\rowcolor[gray]{0.74} Bambara     & bm & T1 & 930    & \cmark & \cmark & \xmark & \xmark \\ \cmidrule{1-8}
\rowcolor[gray]{0.95} Burmese     & my & T1 & 112K   & \xmark & \xmark & \xmark & \cmark \\ \cmidrule{1-8}
\rowcolor[gray]{0.82} English     & en & T5 & 7.24M  & \cmark & \cmark & \cmark & \cmark \\ \cmidrule{1-8}
\rowcolor[gray]{0.70} Ewe         & ee & T1 & 1.3K   & \cmark & \cmark & \xmark & \xmark \\ \cmidrule{1-8}
\rowcolor[gray]{0.90} Hindi       & hi & T4 & 171K   & \cmark & \cmark & \cmark & \cmark \\ \cmidrule{1-8}
\rowcolor[gray]{0.76} Khmer       & km & T1 & 12.8K  & \xmark & \xmark & \xmark & \cmark \\ \cmidrule{1-8}
\rowcolor[gray]{0.85} Kikuyu      & ki & T1 & 2.7K   & \xmark & \xmark & \cmark & \xmark \\ \cmidrule{1-8}
\rowcolor[gray]{0.93} Kyrgyz      & ky & T1 & 76.5K  & \xmark & \cmark & \xmark & \xmark \\ \cmidrule{1-8}
\rowcolor[gray]{0.72} Oromo       & om & T1 & 1.9K   & \cmark & \xmark & \cmark & \xmark \\ \cmidrule{1-8}
\rowcolor[gray]{0.87} Somali      & so & T1 & 14.1K  & \xmark & \cmark & \cmark & \xmark \\ \cmidrule{1-8}
\rowcolor[gray]{0.80} Swahili     & sw & T2 & 127K   & \cmark & \cmark & \cmark & \cmark \\ \cmidrule{1-8}
\rowcolor[gray]{0.96} Tagalog     & tl & T3 & 49.5K  & \xmark & \xmark & \xmark & \cmark \\ \cmidrule{1-8}
\rowcolor[gray]{0.84} Wolof       & wo & T2 & 1.7K   & \cmark & \cmark & \cmark & \xmark \\ \cmidrule{1-8}
\rowcolor[gray]{0.75} Xhosa       & xh & T2 & 2.5K   & \cmark & \cmark & \xmark & \xmark \\
\bottomrule
\end{tabular}}
\caption{Languages (\textbf{Langs.}) with their ISO 639-1 codes (\textbf{ISO.}), resource level (\textbf{Res.}), Wikipedia article counts (\textbf{\#Wiki.}), and dataset membership (\cmark\ = evaluated, \xmark\ = not evaluated). Resource levels (T1--T5) are taken from \citet{joshi-etal-2020-state}, where T1 = the most under-resourced and T5 = the most resourced.}
\label{tab:languages}
\vspace{-0.5em}
\end{table}

\subsection{Experimental Setup} \label{sec:exp_setup}

\sparagraph{Languages.} We select 17 typologically diverse languages based on data availability, using Wikipedia article counts as a proxy for resourcedness following \citet{joshi-etal-2020-state}. Table \ref{tab:languages} lists the selected languages, together with the resourcedness tiers (T1--T5). For simplicity, in our analyses we adopt a coarser language grouping: low-resource (T1, 9 languages), mid-resource (T2 and T3, 5 languages), and high-resource (T4 and T5, 3 languages); this distribution      
reflects our deliberate emphasis on low- and mid-resource languages. 

\rparagraph{Evaluation Datasets.} 
We evaluate on two multi-class \textbf{sequence classification} datasets: (1) \textsc{SIB200}~\cite{adelani-etal-2024-sib} labels the multi-parallel short texts from FLORES-200 \cite{nllb2024scaling} with seven coarse-grained topical classes; (2) \textsc{Taxi1500}~\cite{ma-etal-2025-taxi1500} labels Bible verses (across 1,504 languages) with six topic classes. We couple this with \textbf{token classification}: (1) \textsc{WikiAnn}~\cite{pan-etal-2017-cross, rahimi-etal-2019-massively}, a multilingual NER dataset spanning 176 languages with \texttt{LOC}, \texttt{PER}, and \texttt{ORG} tags in IOB2 format; (2) \textsc{MasakhaNER 2.0}~\cite{adelani-etal-2022-masakhaner}, an NER dataset covering 20 African languages with an additional \texttt{DATE} tag: we combine it with WikiAnn and report joint \textbf{\textsc{NER}} aggregates; (3) \textsc{Massive}~\cite{fitzgerald-etal-2023-massive} is slot filling dataset with 55 fine-grained slot types, spanning 51 languages.   
We report macro-$F_1$ for sequence classification and micro-$F_1$ for token classification.

\rparagraph{Models.} 
We test three different \textit{teacher} LLMs from different families with established multilingual capabilities: Gemma 4 31B-it~\cite{gemmateam2026gemma4technicalreport}, Qwen 3.5 27B~\cite{qwen3.5}, and LLaMA 3.1 8B-Instruct~\cite{grattafiori2024llama3herdmodels}. We fine-tune the following \textit{students}: Multilingual ModernBERT Base~(\textsc{mmBERT})~\cite{marone2026mmbert} as a bidirectional encoder (307M parameters) and  Gemma 3 1B-it~\cite{gemmateam2025gemma3technicalreport}, Qwen 1.5 1.8B~\cite{qwen1.5}, and LLaMA 3.2 1B~\cite{grattafiori2024llama3herdmodels} as causal decoders. 

\rparagraph{Baselines.} We compare student models fine-tuned on generated data against the following baselines.

\noindent \underline{Zero-shot~(\textsc{Zero}).} Like \citet{pecher-etal-2026-better}, we prompt the \textit{teacher} LLMs directly on evaluation data without any fine-tuning, measuring the raw task comprehension of the data generator. 
This provides a reference for the value added by fine-tuning (on data generated by the same model).

\noindent \underline{Few-shot ICL~(\textsc{Few}).} We additionally prompt \textit{student} models with $k$ in-context exemplars drawn randomly from the gold training set; this contrasts fine-tuning on plentiful synthetic data against in-context learning on few gold instances.

\noindent \underline{Steering~(\textsc{Steer}).} We implement the activation steering of \citet{cegin2026wantbettersyntheticdata}, which injects a early-layer quality vector $\mathbf{v}_l$—--computed as the $\ell_2$-normalized difference between mean activations of human-authored and back-translated corpora-—-additively into the residual stream at generation time, steering representations toward the human-authored distribution without modifying the prompt or weights (more in Appendix~\S\ref{sec:steering}).

\noindent \underline{Gold training~(\textsc{Oracle}).} Fine-tuning \textit{student} models on the full gold training set per task and language (Table~\ref{tab:dataset_stats}) establishes the ceiling performance against which we compare the synthetic approaches.
\vspace{0.2em}

\noindent \textbf{Synthesis Methods.} We fine-tune smaller \textit{student} models on the synthetic data generated via the pipeline from \S~\ref{sec:multi_synth}, comparing four strategies: (i) \textbf{ Random~(\textsc{Rand})} randomly samples $n$ instances from the candidate pool and malformed instances are discarded similar to our approach as discussed in \S\ref{sec:multi_synth}; (ii) \textbf{Random-Translate~(\textsc{RandT})} translates randomly sampled English instances (using \textsc{Rand}) into the target language; (iii) \textbf{Diversify~(\textsc{Div})} selects $n$ diverse examples using the diversification strategy from \S~\ref{sec:multi_synth}; (iv) \textbf{Diversify-Translate~(\textsc{DivT})} translate the diversified (\textsc{Div}) English instances into the target language.

\rparagraph{Training and Implementation Details.} Unless specified otherwise, we set the number of generated instances to $N=30,000$ and the number of instances we sample for fine-tuning to $n=5000$. 
For the few-shot ICL baseline (\textsc{Few}), we set $k=2$ per class for sequence classification and $k=2$ total exemplars for token classification, following \citet{pecher-etal-2026-better}. 

\noindent \underline{Diversify and Translate.} We embed instances with the 0.6B multilingual encoder of \citet{zhang2026mlembed}, selected due to its low-resource language coverage, and cluster with K-Means~\cite{1056489} with $K=200$ clusters. For translation, we use NLLB200-3.3B~\cite{nllbteam2022languageleftbehindscaling} for sequence classification. For token classification, we use TransAlign~\cite{ebing-etal-2025-transalign} with a 600M NLLB encoder for span-based label projection (further details in Appendix~\ref{app:transalign}).

\noindent \underline{Student Fine-Tuning.} We fully fine-tune \textsc{mmBERT} for 20 epochs with a batch size of 16, grid-searching learning rates over $\{1e\text{-}5, 2e\text{-}5, 3e\text{-}5, 5e\text{-}5\}$ over 5 runs. We LoRA-tune \cite{hu2022lora} decoder students with rank 16, alpha 16, and dropout 0.05, following \citet{pecher-etal-2026-better}, training for 3 epochs with a learning rate of $3e\text{-}5$ and a batch size of 16. 


\noindent \underline{Prompts.}
We prompt the teacher models both for synthesis and steering (the \textsc{Steer} baseline) with three different prompts: \textbf{(i) Extensive},
based on dataset and task descriptions from the original manuscripts;
\textbf{(ii) Paraphrase}, a rewording of the extensive prompt; and
\textbf{(iii) Generate}, generated by Claude Sonnet 4.6~\cite{anthropic2026sonnet46}. 
For zero-shot (\textsc{Zero}) baseline, we prompt the teacher models and for the few-shot ICL (\textsc{Few}) baselines, we prompt the student LLMs with the same three prompt types. 
We report results averaged across prompt
variants (further details in App.~\ref{sec:prompt}).

\begin{table}[t]
\centering
\resizebox{\linewidth}{!}{
\begin{tabular}{ll cccc}
\toprule
\textbf{Teacher} & \textbf{Method}
& \textbf{SIB200} & \textbf{Taxi1500} & \textbf{NER} & \textbf{MASSIVE} \\
\midrule

\multirow{6}{*}{\rotatebox[origin=c]{90}{\textsc{Gemma T}}}
& \textsc{Zero}   & $64.1$ & $68.6$ & $39.3$ & $30.1$ \\
& \textsc{Steer}  & $48.9$ & $47.9$ & $26.9$ & $27.6$ \\
\cdashline{2-6}
& \textsc{Rand}   & $43.4$ & $47.3$ & $45.0$ & $32.4$ \\
& \textsc{RandT}  & $47.0$ & $49.8$ & $50.3$ & $33.8$ \\
& \textsc{Div}    & $60.8$ \gain{+17.4} & $55.9$ \gain{+8.6} & $61.3$ \gain{+16.3} & $34.7$ \gain{+2.3} \\
& \textsc{DivT}   & $64.9$ \gain{+17.9} & $61.0$ \gain{+11.2} & $63.0$ \gain{+12.7} & $36.4$ \gain{+2.6} \\
\midrule

\multirow{6}{*}{\rotatebox[origin=c]{90}{\textsc{Qwen T}}}
& \textsc{Zero}   & $60.4$ & $67.8$ & $38.0$ & $30.0$ \\
& \textsc{Steer}  & $41.9$ & $46.2$ & $25.8$ & $27.3$ \\
\cdashline{2-6}
& \textsc{Rand}   & $37.9$ & $46.4$ & $42.0$ & $31.7$ \\
& \textsc{RandT}  & $40.3$ & $48.5$ & $46.1$ & $32.7$ \\
& \textsc{Div}    & $53.5$ \gain{+15.6} & $53.5$ \gain{+7.1} & $53.4$ \gain{+11.4} & $33.9$ \gain{+2.2} \\
& \textsc{DivT}   & $56.0$ \gain{+15.7} & $56.1$ \gain{+7.6} & $57.5$ \gain{+11.4} & $35.8$ \gain{+3.1} \\
\midrule

\multirow{6}{*}{\rotatebox[origin=c]{90}{\textsc{LLaMA T}}}
& \textsc{Zero}   & $60.0$ & $62.8$ & $36.5$ & $29.7$ \\
& \textsc{Steer}  & $45.5$ & $43.9$ & $24.1$ & $26.9$ \\
\cdashline{2-6}
& \textsc{Rand}   & $41.6$ & $43.3$ & $39.7$ & $31.4$ \\
& \textsc{RandT}  & $44.7$ & $45.8$ & $43.4$ & $32.3$ \\
& \textsc{Div}    & $58.5$ \gain{+16.9} & $51.6$ \gain{+8.3} & $50.4$ \gain{+10.7} & $33.4$ \gain{+2.0} \\
& \textsc{DivT}   & $62.5$ \gain{+17.8} & $56.6$ \gain{+10.8} & $54.5$ \gain{+11.1} & $35.1$ \gain{+2.8} \\
\midrule

\multirow{1}{*}{}
& \textsc{Oracle} & $69.7$ & $67.3$ & $60.7$ & $76.4$ \\
\bottomrule
\end{tabular}}
\caption{Average F1 (\%) of \textsc{mmBERT} under monolingual prompting,
averaged across all tiers per dataset. \gain{+} gains on \textsc{Div} are vs.\ \textsc{Rand};
\gain{+} gains on \textsc{DivT} are vs.\ \textsc{RandT}. Dashed line separates the baselines.}
\label{tab:mmbert_summary}
\vspace{-0.5em}
\end{table}

\begin{table}[t]
\centering
\resizebox{\linewidth}{!}{
\begin{tabular}{ll cccc}
\toprule
\textbf{Teacher} & \textbf{Student}
& \textbf{SIB200} & \textbf{Taxi1500} & \textbf{NER} & \textbf{MASSIVE} \\
\midrule
\multirow{3}{*}{\rotatebox[origin=c]{90}{\textsc{Few}}}
& \textsc{Gemma 1B}  & 50.7  & 48.0  & 25.6  & 25.9 \\
& \textsc{Qwen 1.8B} & 52.4  & 51.5  & 24.2  & 23.4 \\
& \textsc{LLaMA 1B}  & 47.8  & 49.3  & 22.9  & 21.4 \\
\cdashline{1-6}
\multirow{4}{*}{\rotatebox[origin=c]{90}{\textsc{Gemma T}}}
& \textsc{mmBERT}    & \textbf{64.9} & \textbf{61.0} & \textbf{63.0} & \textbf{36.4} \\
& \textsc{Gemma 1B}  & 61.9          & 57.4          & 59.5          & 35.5          \\
& \textsc{Qwen 1.8B} & 64.1          & 58.8          & 55.3          & 34.9          \\
& \textsc{LLaMA 1B}  & 59.2          & 58.6          & 54.1          & 33.2          \\
\midrule

\multirow{4}{*}{\rotatebox[origin=c]{90}{\textsc{Qwen T}}}
& \textsc{mmBERT}    & \textbf{56.0} & \textbf{56.1} & \textbf{57.5} & \textbf{35.8} \\
& \textsc{Gemma 1B}  & 53.5          & 52.5          & 53.1          & 35.8          \\
& \textsc{Qwen 1.8B} & 55.0          & 51.9          & 51.6          & 34.1          \\
& \textsc{LLaMA 1B}  & 50.9          & 53.8          & 49.9          & 32.4          \\
\midrule

\multirow{4}{*}{\rotatebox[origin=c]{90}{\textsc{LLaMA T}}}
& \textsc{mmBERT}    & \textbf{62.5} & \textbf{56.6} & \textbf{54.5} & \textbf{35.1} \\
& \textsc{Gemma 1B}  & 59.3          & 53.1          & 49.9          & 33.3          \\
& \textsc{Qwen 1.8B} & 61.2          & 50.4          & 47.8          & 33.6          \\
& \textsc{LLaMA 1B}  & 56.6          & 54.3          & 44.6          & 32.0          \\
\bottomrule
\end{tabular}}
\caption{\textsc{DivT} (our best method) performance under monolingual prompting,
for all teacher--student combinations. Dashed line separates the baseline~(\textsc{Few}).
\textbf{Bold}: the best student per teacher and dataset.}
\label{tab:divt_all_students}
\vspace{-1em}
\end{table}

\begin{table}[t]
\centering
\resizebox{\linewidth}{!}{
\begin{tabular}{l l cccc}
\toprule
\textbf{Dataset} & \textbf{Method}
& \textbf{Low} & \textbf{Mid} & \textbf{High} & \textbf{Avg.} \\
\midrule

\multirow{6}{*}{SIB200}
& \textsc{Rand}   & 38.2 & 38.3 & 48.6 & 41.7 \\
& \textsc{RandT}  & 42.5 & 41.8 & 51.8 & 45.4 \\
& \textsc{Div}    & 54.1 \gain{+15.9} & 52.2 \gain{+13.9} & 68.4 \gain{+19.8} & 58.2 \gain{+16.5} \\
& \textsc{DivT}   & 59.1 \gain{+16.6} & 56.8 \gain{+15.0} & 71.8 \gain{+20.0} & 62.6 \gain{+17.2} \\
& \quad$\Delta_{\textsc{DivT}-\textsc{Div}}$ & \gain{+5.0} & \gain{+4.6} & \gain{+3.4} & \gain{+4.4} \\ \cdashline{2-6}
& \textsc{Oracle} & 60.2 & 62.9 & 77.8 & 67.0 \\
\midrule

\multirow{6}{*}{Taxi1500}
& \textsc{Rand}   & 39.8 & 48.8 & 50.4 & 46.3 \\
& \textsc{RandT}  & 44.1 & 51.5 & 51.9 & 49.2 \\
& \textsc{Div}    & 46.4 \gain{+6.6} & 59.1 \gain{+10.3} & 59.0 \gain{+8.6} & 54.8 \gain{+8.5} \\
& \textsc{DivT}   & 51.0 \gain{+6.9} & 63.9 \gain{+12.4} & 64.5 \gain{+12.6} & 59.8 \gain{+10.6} \\
& \quad$\Delta_{\textsc{DivT}-\textsc{Div}}$ & \gain{+4.6} & \gain{+4.8} & \gain{+5.5} & \gain{+5.0} \\ \cdashline{2-6}
& \textsc{Oracle} & 53.5 & 68.0 & 73.8 & 65.1 \\
\midrule

\multirow{6}{*}{NER}
& \textsc{Rand}   & 43.8 & 43.7 & 46.3 & 44.6 \\
& \textsc{RandT}  & 49.2 & 46.1 & 52.9 & 49.4 \\
& \textsc{Div}    & 56.4 \gain{+12.6} & 64.2 \gain{+20.5} & 62.3 \gain{+16.0} & 61.0 \gain{+16.4} \\
& \textsc{DivT}   & 58.1 \gain{+8.9} & 66.1 \gain{+20.0} & 63.9 \gain{+11.0} & 62.7 \gain{+13.3} \\
& \quad$\Delta_{\textsc{DivT}-\textsc{Div}}$ & \gain{+1.7} & \gain{+1.9} & \gain{+1.6} & \gain{+1.7} \\ \cdashline{2-6}
& \textsc{Oracle} & 51.4 & 64.1 & 63.6 & 59.7 \\
\midrule

\multirow{6}{*}{MASSIVE}
& \textsc{Rand}   & 22.5 & 25.9 & 43.9 & 30.8 \\
& \textsc{RandT}  & 23.8 & 27.3 & 45.4 & 32.2 \\
& \textsc{Div}    & 24.9 \gain{+2.4} & 28.3 \gain{+2.4} & 46.0 \gain{+2.1} & 33.1 \gain{+2.3} \\
& \textsc{DivT}   & 26.7 \gain{+2.9} & 30.1 \gain{+2.8} & 47.6 \gain{+2.2} & 34.8 \gain{+2.6} \\
& \quad$\Delta_{\textsc{DivT}-\textsc{Div}}$ & \gain{+1.8} & \gain{+1.8} & \gain{+1.6} & \gain{+1.7} \\ \cdashline{2-6}
& \textsc{Oracle} & 67.4 & 78.0 & 79.3 & 74.9 \\

\bottomrule
\end{tabular}}
\caption{Results for \textsc{mmBERT} as student across language tiers (adapted from \citet{joshi-etal-2020-state}), with \textsc{Gemma 31B} as the teacher. Gains (\gain{+}) of \textsc{Div} are over \textsc{Rand} and of \textsc{DivT} over \textsc{RandT}; $\Delta_{\textsc{DivT}-\textsc{Div}}$ isolates the gain from translation.}
\label{tab:mmbert_gemma_per_tier}
\vspace{-0.5em}
\end{table}






\subsection{Results and Discussion}
\noindent \textbf{Diversify\,+\,Translate works.} Table~\ref{tab:mmbert_summary} summarizes the results with monolingual prompting and \textsc{mmBERT} as the student model. Diversity-based sampling (\textsc{Div}) consistently outperforms random sampling (\textsc{Rand}) for all tasks and teachers, with gains of up to $\sim$17
points on \textsc{SIB200} and \textsc{NER} with \textsc{Gemma T} (i.e., Gemma 4 31B-it as Teacher). 
Translating English synthetic data improves over both in-language random sampling (\textsc{RandT} vs.\,\textsc{Rand}, upto 5.3pp on NER) and diversified sampling (\textsc{DivT} vs.\, \textsc{Div}, upto 5.1pp on SIB200): the gains are most prominent 
on \textsc{SIB200} and \textsc{NER} (+4-5 pp).  
Our \textsc{DivT} approach scores best across the board, reflecting the combined strength of 
high-quality synthetic data in English and dedicated MT models.

Zero-shot teacher prompting (\textsc{Zero}) is competitive in sequence classification, in many cases 
outperforming \textsc{DivT}; but it falls substantially behind (sometimes more than 20 pp) on token classification. 
This, we believe, reflects the inherent difficulty of generation for token-level prediction, which
requires assigning labels to individual tokens based on contextual
dependencies~\citep{lample-etal-2016-neural}, as opposed to the single-label assignment
required for sequence classification. 
The steering baseline (\textsc{Steer}) underperforms our synthesis methods likely due to representational misalignment arising from insufficient low-resource language coverage in LLM
pretraining~\citep{mahmoud-etal-2026-improving}. 
Finally, training on gold data (\textsc{Oracle}) beats training on any synthetic variant except on NER, where \textsc{Div} and \textsc{DivT} with \textsc{GemmaT} surpass it, likely due to the small amount gold training instances (cf. Table~\ref{tab:dataset_stats}) .

\rparagraph{Coupled with translation, diversification helps across all language tiers.} 
Establishing \textsc{DivT} as the best synthesis strategy, we investigate the contribution of diversification (over translation) across language tiers in Table~\ref{tab:mmbert_gemma_per_tier}. 
We find that \textsc{DivT} consistently outperforms \textsc{RandT} across all datasets and tiers, with substantial gains for low-resource languages~(e.g., $+16.6$ pp.\ on \textsc{SIB200} and $+8.9$ pp.\ on \textsc{NER}). 
On \textsc{SIB200}, \textsc{DivT} nearly matches the \textsc{Oracle} ceiling for low-resource languages ($59.1$ vs.\ $60.2$), and on \textsc{NER} it even exceeds it ($58.1$ vs.\ $51.4$). It should be noted that gold training sets for the least-resourced NER languages contain as few as 100 instances (cf. Table~\ref{tab:dataset_stats}): when gold data is that scarce, the abundant synthetic data wins, despite being quite noisy ~\cite{pecher-etal-2026-better}. 
\textsc{DivT} produces substantial gains for high-resource languages too, suggesting that semantic diversity is broadly beneficial, regardless of the resourcedness level. \textsc{Massive} is an outlier: despite consistent gains across tiers (\textsc{DivT} $+2.9$ pp.\ over \textsc{RandT} at T1), \textsc{DivT} remains far below the \textsc{Oracle} ($34.8$ vs.\ $74.9$ avg.). We attribute this to the \textsc{Massive}'s fine-grained label space of 55 slot types, many underrepresented in synthetic data, and its massive gold training set ($11.5$K instances, Table~\ref{tab:dataset_stats}), with the former 
pointing to synthesis for token-level tasks with many labels as a challenging setup that requires more attention.   

\rparagraph{Small encoders are (still) competitive task-specific models.} Table~\ref{tab:divt_all_students} summarizes the results of our best synthesis strategy, \textsc{DivT}, for different teacher-student combinations. \textsc{mmBERT}, an encoder model, outperforms all three autoregressive decoders 
across the board, confirming findings from prior work~\cite{pecher-etal-2026-better}. We find
\textsc{Gemma T} to be the best teacher, which we attribute to is massively
multilingual training covering 140
languages~\cite{gemmateam2025gemma3technicalreport,miranda2026polyglotteachersevaluatinglanguage}.
Comparing the few-shot ICL with gold exemplars~(\textsc{Few}) against fine-tuning on data synthesized with \textsc{DivT}, we find that the former dramatically underperforms the latter, with gaps cratering on token classification tasks 
(e.g., $25.6$ vs.\ $59.5$ on \textsc{NER} for \textsc{Gemma 1B}). 

\begin{figure}
    \centering
    \includegraphics[width=0.9\linewidth]{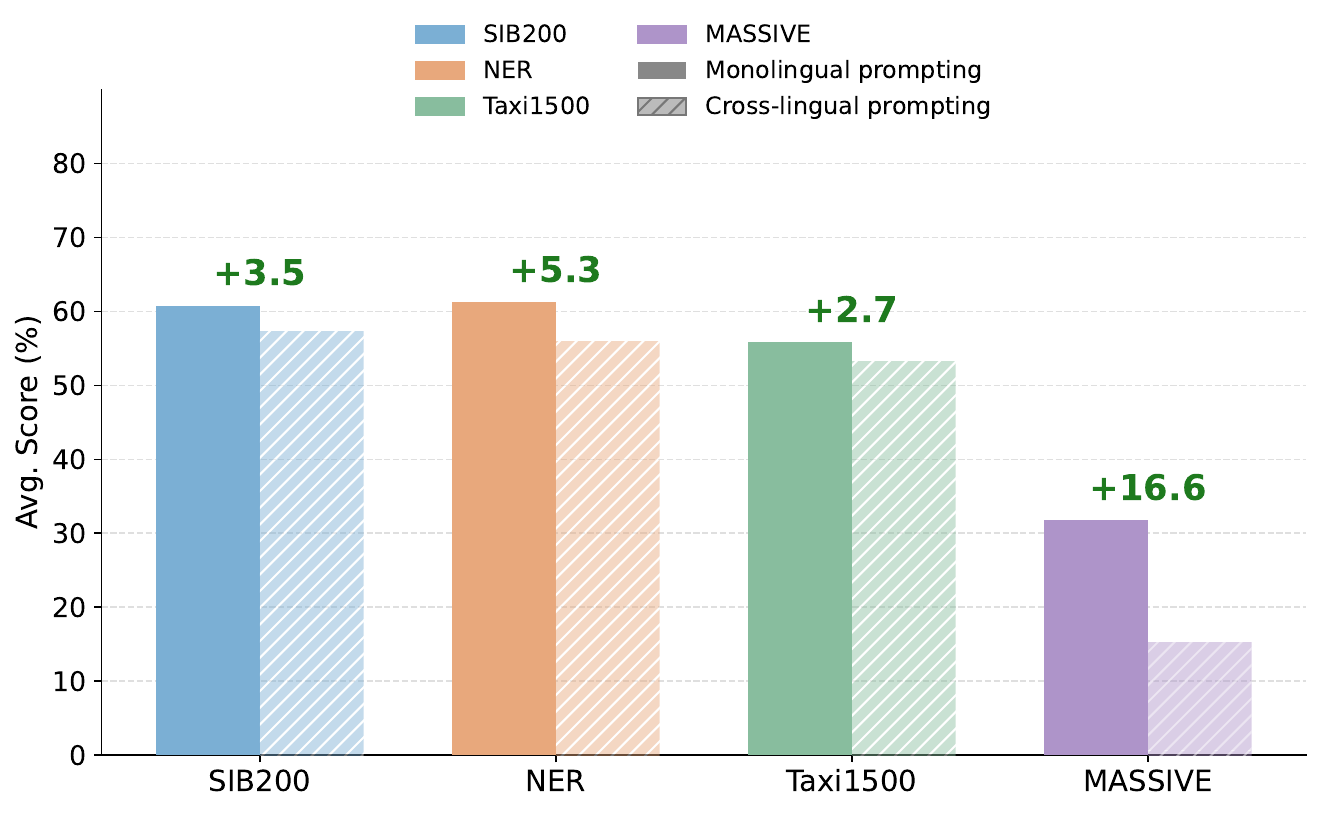}
    \caption{Results with monolingual vs cross-lingual prompting (teacher: \textsc{Gemma T}, student: \textsc{mmBERT}).}
    \label{fig:mono_vs_cross_small}
\end{figure}

\subsection{Further analysis} \label{sec:further_analysis}
We report further analyses with our best teacher-student combination: \textsc{Gemma T} and \textsc{mmBERT}.

\rparagraph{Monolingual vs.\ cross-lingual prompting.} Figure~\ref{fig:mono_vs_cross_small} summarizes the results:  monolingual prompting consistently outperforms cross-lingual prompting for synthetic data generation, which we largely attribute to \textit{language confusion}~\citep{marchisio-etal-2024-understanding, sterz-etal-2025-recover}, the tendency of LLMs to respond in the language of the prompt rather than the requested one.\footnote{We exclude Tier 5 in this analysis for \textsc{Massive} since it contains only English which is invariant to the prompting strategy} This effect is most pronounced on token-level tasks, where surface-form fidelity directly affects label quality. Figure~\ref{fig:mono_vs_cross} shows that this finding also extends to the baselines, zero-shot LLM prompting (\textsc{Zero}) and \texttt{Steer}.  

\begin{figure}
    \centering
    \includegraphics[width=\linewidth]{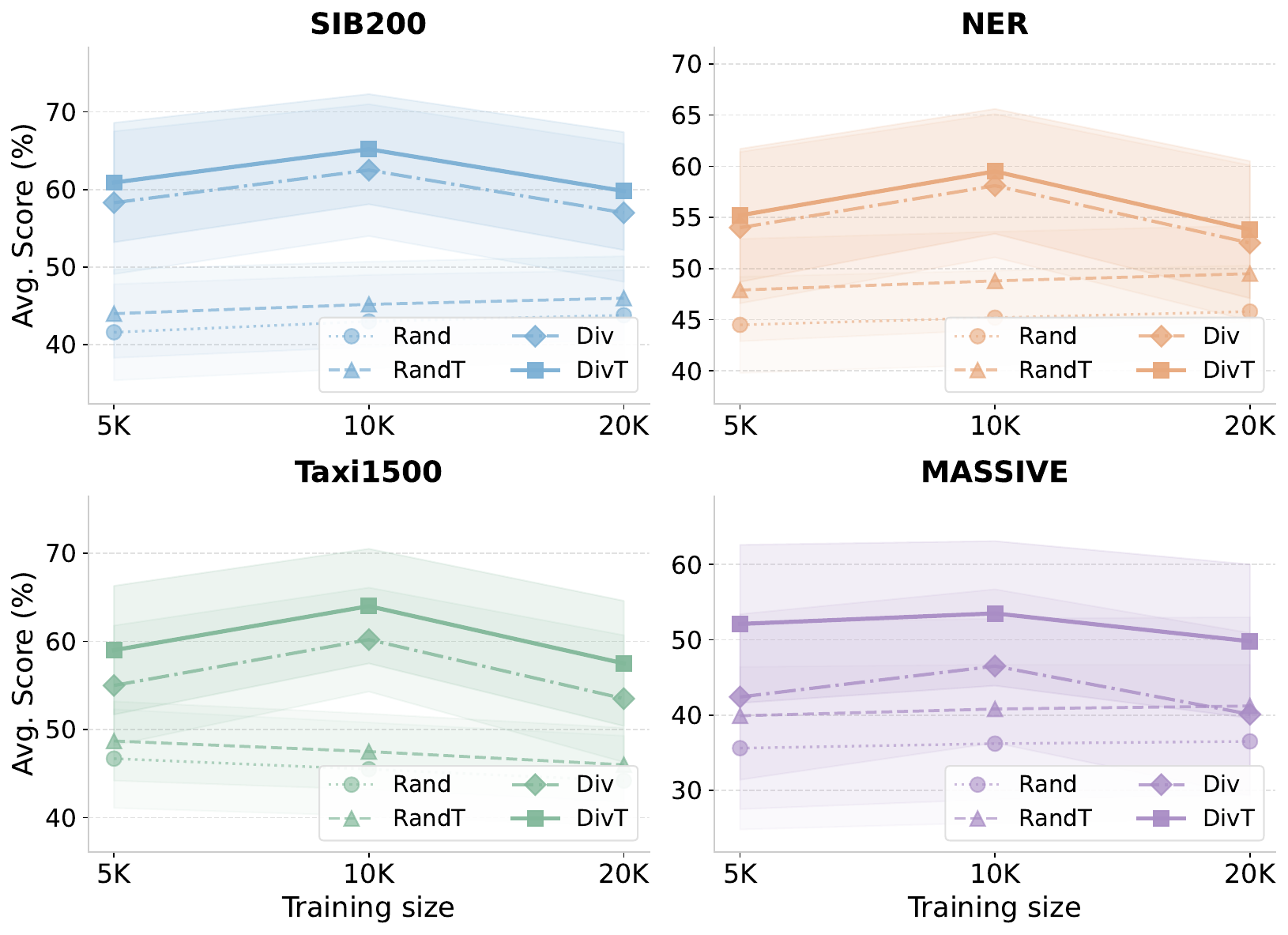}
    \caption{Performance with different sample sizes across all datasets}
    \label{fig:sampling_diverse}
\end{figure}

\rparagraph{Size of synthetic data.} We next test how the size of synthetic datasets, across $\{5K, 10K, 20K\}$, affects the performance of fine-tuned students. Figure~\ref{fig:sampling_diverse} reveals that it is possible to lose performance by adding more synthetic training instances (we see gains at 10K compared to 5K, but mostly losses at 20K compared to 10K). 
This finding is consistent with observations that uniform formatting of synthetic data leads to pattern overfitting beyond a certain saturation point~\citep{chen-etal-2024-unveiling-flaws}. i.e., the LLM-generated corpora propagate and amplify teacher biases at scale~\citep{li-etal-2026-understanding-mitigating}, which is particularly damaging for token classification where label noise compounds with scale.

\begin{figure}
    \centering
    \includegraphics[width=\linewidth]{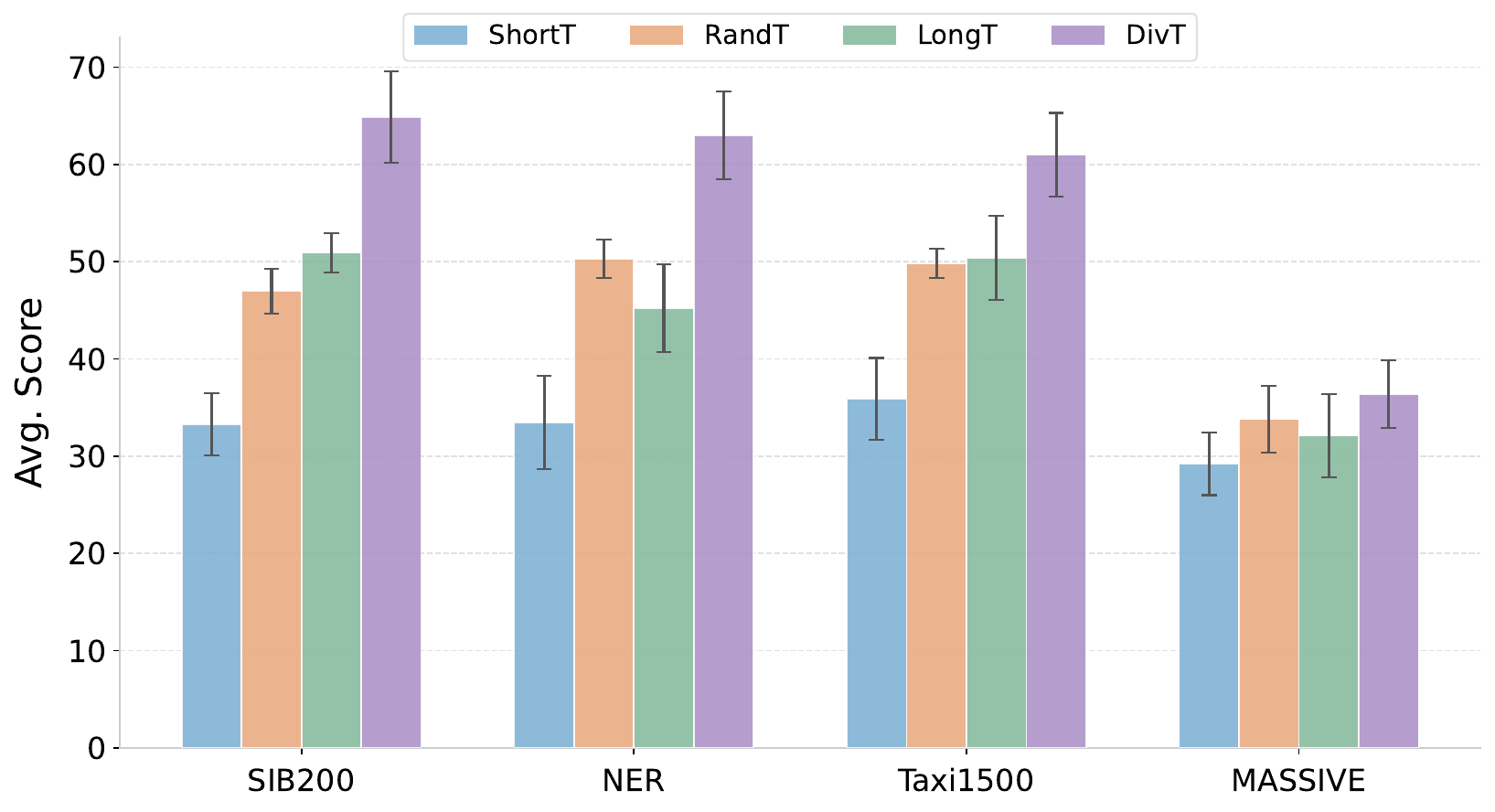}
    \caption{Results for different sampling strategies.}
    \label{fig:sampling}
    \vspace{-0.5em}
\end{figure}

\rparagraph{Length-based selection.} We investigate the role of \textit{exemplar length} as a selection criterion, comparing \textsc{ShortT}~(shortest instances), \textsc{LongT}~(longest instances), and \textsc{RandT}~(random sampling) against \textsc{DivT}. Figure~\ref{fig:sampling} shows that \textsc{LongT} outperforms \textsc{RandT} on sequence classification tasks (\textsc{SIB200}, \textsc{Taxi1500}), where longer examples provide richer signal. However, on token classification tasks (\textsc{NER}, \textsc{Massive}), \textsc{RandT} surpasses \textsc{LongT}: this is because random sampling yields more diverse label tokens, in line with the findings from \citet{lauscher-etal-2020-zero}. Expectedly, \textsc{ShortT} yields worst performance. \textsc{DivT} offers the best results overall, rendering semantic diversity a more effective selection criterion than instance length.


\begin{table}[t]
\centering
\resizebox{\linewidth}{!}{
\begin{tabular}{ll l cc cc}
\toprule
& & & \multicolumn{2}{c}{\textbf{In-domain (MNLI)}} & \multicolumn{2}{c}{\textbf{OOD (FEVER)}} \\
\cmidrule(lr){4-5} \cmidrule(lr){6-7}
\textbf{Type} & \textbf{Prompt} & \textbf{Student}
& \textbf{\textsc{Rand}} & \textbf{\textsc{Div}}
& \textbf{\textsc{Rand}} & \textbf{\textsc{Div}} \\
\midrule

\multirow{3}{*}{\textit{Inference}}
& \multirow{3}{*}{--}
& \textsc{Gemma 31B} & \multicolumn{2}{c}{65.1} & \multicolumn{2}{c}{54.1} \\
& & \textsc{Qwen 27B}  & \multicolumn{2}{c}{63.6} & \multicolumn{2}{c}{54.0} \\
& & \textsc{LLaMA 8B}  & \multicolumn{2}{c}{61.0} & \multicolumn{2}{c}{51.0} \\
\midrule

\multirow{4}{*}{\textit{Trained}}
& \multirow{4}{*}{\textsc{Zero-shot}}
& \textsc{mmBERT} & 50.7 & 54.1          & 54.9          & 59.9 \\
& & \textsc{Gemma 1B}   & 52.3 & 55.6          & 52.6          & 56.9 \\
& & \textsc{LLaMA 1B}   & 51.4 & 54.7          & 53.9          & 58.9 \\
& & \textsc{Qwen 1.8B}  & 52.9 & \textbf{56.7} & 55.9          & \textbf{60.7} \\
\midrule

\multirow{4}{*}{\textit{Trained}}
& \multirow{4}{*}{\textsc{Few-shot}}
& \textsc{ModernBERT} & 51.0 & \textbf{63.9}          & 40.4          & 42.9          \\
& & \textsc{Gemma 1B}   & 57.1 & 60.9          & 48.0          & 50.3          \\
& & \textsc{LLaMA 1B}   & 56.3 & 59.6          & 46.7          & 48.9          \\
& & \textsc{Qwen 1.8B}  & 57.9 & 62.3 & 49.0          & \textbf{51.3} \\

\bottomrule
\end{tabular}}
\caption{In-domain (\textsc{MNLI}) and out-of-domain (\textsc{FEVER}) performance for synthetic data generation with in-context exemplars (\textit{few-shot}). \textit{Inference}: direct zero-shot inference with the teacher model (no training). \textit{Trained}: performance of fine-tuned student models trained on synthetic data generated by \textsc{Gemma T} prompted with (\textit{few-shot}) or without (zero-shot) in-context exemplars, under random (\textsc{Rand}) and diversity-based (\textsc{Div}) sample selection.
}
\label{tab:mnli_ood}
\vspace{-0.5em}
\end{table}

\section{Out-of-Domain Generalization} \label{sec:ood}
Few-shot prompting is \textit{de facto} the default paradigm in multilingual synthetic data generation~\citep{whitehouse-etal-2023-llm, anikina-etal-2025-rigorous, pecher-etal-2026-better}, implicitly assumed to be better than zero-shot synthesis. We put this assumption to the test by comparing the effects of few-shot and zero-shot synthesis under a downstream domain transfer, evaluating the extent to which fine-tuned students generalize to unseen domains in each case.

\rparagraph{Experimental Setup.} We use Natural Language Inference~(NLI)~\cite{maccartney-manning-2008-modeling} as the task of our choice for this evaluation and resort to the multi-domain multilingual NLI dataset from \citet{laurer_less_2022}. 
We select the \textsc{MNLI} portion~\cite{N18-1101} of the data, with instances that have short texts as both premises and hypotheses, as our in-domain dataset and take 
\textsc{FeverNLI}~\cite{10.1609/aaai.v33i01.33016859} as our out-of-domain evaluation data, because its instances' hypothese are fact-checking claims and premises are entire Wikipedia articles.
We evaluate for the following languages (tiers from \citet{joshi-etal-2020-state}): Pashto (T1), Marathi, Swahili (T2), Bengali (T3), Vietnamese, Hindi (T4), and Arabic (T5). 
We use monolingual prompting throughout this analysis due to its tested effectiveness (cf.~\S\ref{sec:further_analysis}) and evaluate the following strategies: \textbf{(i) Inference.} prompting the \textit{teacher} models in a zero-shot setup for evaluation on both the datasets. \textbf{(ii) Trained.} evaluating the \textit{student} models with synthetic data generated by the best \textit{teacher} model, \textsc{Gemma 31B}~(\textsc{Gemma T}). For data generation, we prompt the \textit{teacher} model with only task description~(termed as \textsc{Zero-Shot}) and with $2$ in-context exemplars per label as in our prior few-shot evaluation~(termed \textsc{Few-Shot}). We then apply the \textsc{Rand} (random sampling) and \textsc{Div} (diversity sampling) strategies.

\rparagraph{Results.}
Table~\ref{tab:mnli_ood} displays the results. Across all student models, zero-shot generation with diversity-based selection (\textsc{Div}) yields the strongest OOD generalization, with \textsc{mmBERT} achieving 59.9\% on \textsc{FEVER}---a performance better than direct inference from the much larger \textsc{Gemma 31B} teacher (54.1\%): this goes to show that compact students trained on diverse synthetic data---not biased with domain-specific in-context exemplars---can match the inference performance of much larger models. 
Few-shot generation consistently improves in-domain performance across all students (e.g., \textsc{mmBERT} +9.8 pp over zero-shot), but at the cost of substantial OOD degradation of up to $-$17 pp, confirming that MNLI exemplars bias the generated data towards the training distribution, which then hinders students' generalization to unseen domains~\cite{hosseini-etal-2024-synthetic}. 
Diversity-based selection~(\textsc{Div}) consistently outperforms random selection~(\textsc{Rand}) within every prompt and student combination, further validating the importance of semantic diversity for producing robust synthetic data. This leads us to the following twofold recommendation. If the goal is good cross-domain performance, practitioners should 
focus on writing effective task descriptions ~\cite{wang-etal-2022-super} and omit in-context exemplars. Conversely, optimization of in-domain performance should favor synthesis with in-context instances. 

\begin{table}[t]
\centering
\resizebox{\linewidth}{!}{
\begin{tabular}{l cccccc}
\toprule
\textbf{Paper} & \textbf{\# Langs.} & \textbf{\# Low-res.}  & \textbf{Typ.} & \textbf{Fam.} & \textbf{Geo.} \\
\midrule
Ours                                          & 17 & \textbf{9} & \textbf{0.654} & 0.412 & 1.221 \\
\citet{anikina-etal-2025-rigorous}            & 11 & 1                   & 0.551          & 0.636 & 1.349 \\
\citet{pecher-etal-2026-better}               & 11 & 1                  & 0.551          & 0.636 & 1.349 \\
\citet{cegin2026wantbettersyntheticdata}      & 11 & 3                   & 0.457          & 0.273 & 1.322 \\
\citet{whitehouse-etal-2023-llm}              & 21 & 3                   & 0.617          & \textbf{0.667} & \textbf{1.684} \\
\bottomrule
\end{tabular}}
\caption{Comparison of language sample diversity across studies. \textbf{\#\,Langs.} = number of evaluation languages.
\textbf{\#\,Low-res.} = number of T1 languages following \citet{joshi-etal-2020-state}.
\textbf{Typ.}, \textbf{Fam.}, and \textbf{Geo.} denote the typology, family, and geography indices following \citet{ponti-etal-2020-xcopa}.
\textbf{Bold}: best in each column.}
\label{tab:language_diversity}
\end{table}
\section{Related Work}
\subparagraph{Synthetic Data Generation.} With the advent of large language models, synthetic data generation has emerged as a scalable approach to create training data across diverse tasks and languages~\citep{yang2026selfimprovement, schaffelder-gatt-2026-synthetic}. In multilingual settings, prior work has predominantly relied on few-shot in-context exemplars sampled from ground-truth datasets to guide generation. \citet{whitehouse-etal-2023-llm} generate synthetic data for commonsense reasoning tasks such as XCOPA~\citep{ponti-etal-2020-xcopa} using 5 gold instances as demonstrations, while \citet{anikina-etal-2025-rigorous} and \citet{cegin2026wantbettersyntheticdata} generate data for sequence classification tasks such as SIB200~\cite{adelani-etal-2024-sib} using 5 or 10 demonstrations per label. In this work, we depart from this paradigm and instead focus on zero-shot synthetic data generation followed by diversity-based sample selection and translation into low-resource languages. Furthermore, we empirically show in \S\ref{sec:ood} that few-shot prompted synthetic data fails to generalize to out-of-domain distributions, highlighting a fundamental limitation of exemplar-guided generation in capturing the diversity and distributional characteristics of unseen domains~\citep{hosseini-etal-2024-synthetic}.

\rparagraph{Languages.} To quantify the typological diversity of our language sample, we adopt three indices following \citet{ponti-etal-2020-xcopa}. The \textbf{typology index} averages the Shannon entropy of 103 binary URIEL features~\citep{littell-etal-2017-uriel, wals} across languages, where higher entropy indicates greater structural diversity. The \textbf{family index} is the ratio of distinct language families to sample size. The \textbf{geography index} is the Shannon entropy over WALS macro-areas. Additionally, we compute number of low-resource languages as per the taxonomy of \citet{joshi-etal-2020-state} as described in Sec~\S\ref{sec:exp_setup}. We show the comparison of this work in light of contemporary approaches~\cite{whitehouse-etal-2023-llm, anikina-etal-2025-rigorous, pecher-etal-2026-better, cegin2026wantbettersyntheticdata} in Table~\ref{tab:language_diversity}. Although our approach lacks diversity in terms of family and geographical index due to the dominance of African languages, our work exhibits the highest typological diversity with our evaluation based on truly low-resource languages with 9 out of 17 languages in our evaluation $\sim 52.9\%$ being low-resource making this work more informative.

\rparagraph{Tasks.} Prior work on multilingual synthetic data generation has primarily focused on sequence-level tasks such as intent classification~\citep{anikina-etal-2025-rigorous, pecher-etal-2026-better}, sentiment analysis~\citep{anikina-etal-2025-rigorous, cegin2026wantbettersyntheticdata}, topic classification~\citep{anikina-etal-2025-rigorous, cegin-etal-2026-rose, pecher-etal-2026-better}, and sarcasm detection~\citep{pecher-etal-2026-better}, as well as commonsense reasoning~\citep{whitehouse-etal-2023-llm}. \citet{miranda2026polyglotteachersevaluatinglanguage} focus on supervised finetuning data generation for cultural~\cite{singh-etal-2025-global} and mathematical reasoning~\cite{shi2023language} benchmarks. In contrast, we additionally evaluate on token classification tasks, which are inherently more challenging due to the need to model label dependencies~\citep{lample-etal-2016-neural} and detecting span boundaries~\citep{tan2020boundary}. Furthermore, while prior work relies predominantly on cross-lingual prompting, we systematically compare monolingual and cross-lingual prompting strategies, an axis largely overlooked in existing work.

\rparagraph{Diversity-based sampling.} Selecting informative training samples is a well-established paradigm for reducing training costs while maintaining model performance~\citep{3666122.3668522, 3692070.3694581}. Prior work has relied on surface-level heuristics such as response length as a proxy for informativeness~\citep{liu-etal-2025-take, xia-etal-2025-rethinking}, while others leverage embedding-based clustering to select semantically diverse subsets~\citep{yu2024diversifyconquerdiversitycentricdata}. However, these approaches are restricted to English datasets and monolingual settings. To the best of our knowledge, we are the first to apply clustering-based diversity selection to multilingual synthetic data, using it to curate training corpora for \textit{student} models across diverse low-resource languages.

\section{Conclusion}
In this work, we proposed a \textit{diversify and translate} pipeline for multilingual synthetic data generation targeting low-resource languages. We demonstrated that diversity-based instance selection consistently outperforms random sampling (by up to 15.9 pp. for the least-resourced languages), nearly matching the performance of gold training data. Translating diversified English synthetic instances into target languages with a dedicated MT model brings additional gains of 2-5 points, confirming the value of translation-based cross-lingual transfer paradigm, here applied to synthetic data.

We further showed that zero-shot synthetic data generation with diversity-based selection yields significantly stronger out-of-domain generalization than few-shot exemplar-guided generation, which, despite improving in-domain performance, overfits to seen domains and drastically degrades OOD performance. We hope our findings encourage future work to move beyond high-resource languages and few-shot generation paradigms, and to prioritize semantic diversity as a core principle in synthetic data curation for truly low-resource settings.

\section*{Limitations}
While our proposed `\textit{diversify-then-translate}' strategy demonstrates superior performance across languages and tasks, there are several limitations that warrant attention in future work.

\paragraph{Translation Model.} Our \textit{translate} step relies on a MT model~\cite{nllbteam2022languageleftbehindscaling} to map synthetic English 
instances into target languages, making downstream performance sensitive to translation 
quality. While we limit the scope of 
this study to a single MT model, we expect that stronger or language-specific translation 
models would further improve performance, particularly for the lowest-resource languages 
where translation quality is the primary bottleneck.

\paragraph{Human evaluation.} Following prior work~\cite{anikina-etal-2025-rigorous, 
pecher-etal-2026-better}, we use downstream task performance as a proxy for synthetic data 
quality. Due to the languages covered in our evaluation --- particularly the truly 
low-resource ones --- finding native speakers was infeasible, and we acknowledge this as a limitation. We encourage future work to 
develop standardized human evaluation protocols for synthetic data quality assessment in 
low-resource settings.

\paragraph{Language Model Bias.} Large language models are often criticized for encoding biases that reflect the data they are trained on and the preferences embedded in their training processes~\cite{gallegos-etal-2024-bias}. Since our approach relies on using LLMs as \textit{teachers}, these biases may be propagated to the generated instances and subsequently affect the downstream models trained on them. We donot account for such biases in our evaluation but acknowledge this as a limitation as in prior works~\cite{anikina-etal-2025-rigorous}.

\section*{Acknowledgments}
The authors
gratefully acknowledge the computing time granted
by the John von Neumann Institute for Computing
(NIC) and provided on the supercomputer JURECA~\cite{thornig2021jureca} at Jülich Supercomputing Centre (JSC) along with the computing time provided to them at the NHR Center NHR4CES at TU Darmstadt (project number p0028739). This is funded by the Federal Ministry of Research, Technology and Space, and the state governments participating on the basis of the resolutions of the GWK for national high performance computing at universities (\url{www.nhr-verein.de/unsere-partner}).

.



\bibliography{custom}

\appendix

\section{Full Results Tables}
\label{sec:full_results}
\begin{figure*}
    \centering
    \includegraphics[width=\linewidth]{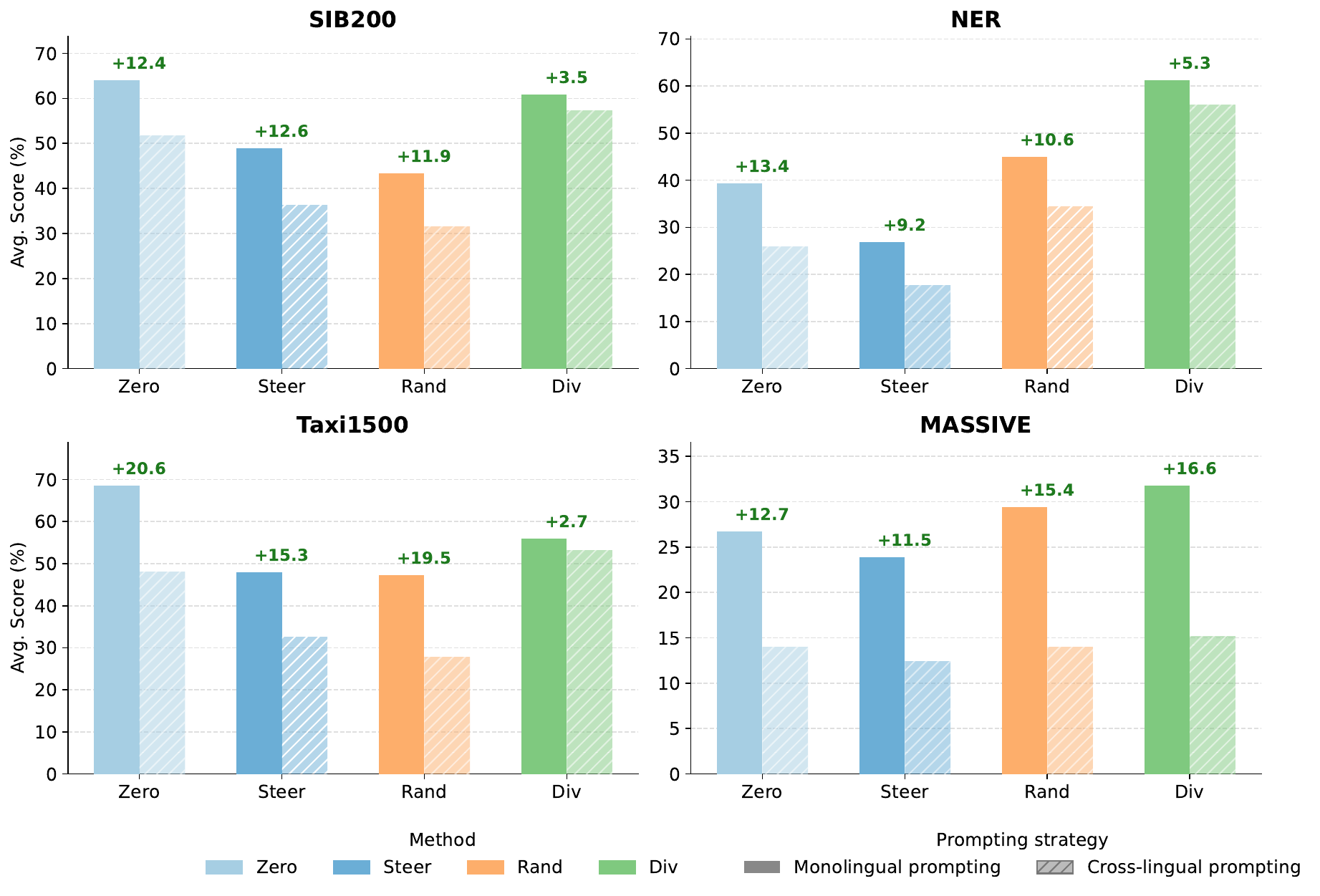}
    \caption{Monolingual vs cross-lingual prompting for all datasets. Teacher: \textsc{Gemma T} and student: \textsc{mmBERT}}
    \label{fig:mono_vs_cross}
\end{figure*}

We show the full results table for mono-lingual prompting with respect to \textsc{SIB200} in Table~\ref{tab:sib200_mono_delta}, \textsc{Taxi1500} in Table~\ref{tab:taxi1500_mono_delta}, \textsc{NER} in Table~\ref{tab:wikiann_mono_delta} and \textsc{Massive} in Table~\ref{tab:massive_mono_delta}. We present the cross-lingual prompting plots in comparison to mono-lingual prompting in Figure~\ref{fig:mono_vs_cross}. Since the only Tier 5 language is English in \textsc{Massive}, which is unaffected by the prompting strategy, we exclude T5 from the cross-lingual \textsc{Massive} results (Table~\ref{tab:massive_cross_lingual}) and provide the corresponding monolingual results without T5 in Table~\ref{tab:massive_mono_delta_t5} for direct comparison. Figures~\ref{fig:mono_vs_cross_small} and \ref{fig:mono_vs_cross} summarize the monolingual vs. cross-lingual comparison.

\begin{table}[t]
\centering
\resizebox{!}{0.4\linewidth}{
\begin{tabular}{llrrr}
\toprule
\textbf{Data.} & \textbf{Lang.} & \textbf{Train} & \textbf{Valid} & \textbf{Test} \\
\midrule
\textsc{SIB200}         & All & 701   & 99    & 204   \\ \cmidrule{1-5}
\textsc{Taxi1500}       & All & 860   & 106   & 111   \\ \cmidrule{1-5}
\textsc{Massive}        & All & 11.5K & 2.03K & 2.98K \\ \cmidrule{1-5}
\multirow{6}{*}{\textsc{WikiAnn}}
                        & ar  & 20K   & 10K   & 10K   \\
                        & en  & 20K   & 10K   & 10K   \\
                        & hi  & 5K    & 1K    & 1K    \\
                        & sw  & 1K    & 1K    & 1K    \\
                        & so  & 100   & 100   & 100   \\
                        & ky  & 100   & 100   & 100   \\ \cmidrule{1-5}
\multirow{4}{*}{\textsc{MasakhaNER}}
                        & bm  & 4.46K & 638   & 1.27K \\
                        & wo  & 4.59K & 656   & 1.3K  \\
                        & xh  & 5.72K & 817   & 1.63K \\
                        & ee  & 3.51K & 501   & 1K    \\
\bottomrule
\end{tabular}}
\caption{Statistics for the datasets used in our evaluation along with language-specific splits.}
\label{tab:dataset_stats}
\end{table}


\section{Computational Costs and Packages}
For synthetic data generation and zero-shot inference, \textsc{Zero} along with the few-shot inference, \textsc{Few} inference, we employ the vLLM library across all models, 
running experiments on a single node with 4 $\times$ A100 GPUs. For training \textit{student} models, we use the transformers library. Each per-language 
generation run takes approximately 24 GPU hours. We fine-tune \textsc{mmBERT} on a 
single GPU, with each run completing in approximately 1 hour. For the decoder-only 
student models (\textsc{Gemma 1B}, \textsc{Qwen 1.8B}, \textsc{LLaMA 1B}), we perform 
fine-tuning on a single node with 2 $\times$ A100 GPUs, with each run taking 
approximately 10 hours.

\section{Hyper-parameters}
For the data generation methods and Steering, we use temperaure 0.95, top\_p 0.95 and a repetition penalty of 1.7 to ensure diversity. For decoder model finetuning, we use LoRA with rank 16, alpha 16 and dropout 0.05 and use learning rate of 3e-5 as in \citet{pecher-etal-2026-better} with greedy decoding.  We show the hyper-parameters for \textsc{mmBERT} finetuning in Table~\ref{tab:hp-finetuning} and inference parameters for \textsc{Zero} and \textsc{Few} in Table~\ref{tab:hp-inference}

\begin{table}[h]
\centering
\small
\resizebox{\linewidth}{!}{
\begin{tabular}{lcccc}
\toprule
& \textbf{MASSIVE} & \textbf{NER} & \textbf{SIB200} & \textbf{Taxi1500} \\
\midrule
Optimizer          & \multicolumn{4}{c}{AdamW, linear decay} \\
Learning rate      & 5e-5 & 2e-5 & 2e-5 & 2e-5 \\
Batch size         & 16 & 16 & 16 & 16 \\
Epochs             & 20   & 20   & 20   & 20 \\
Max.\ input length & 512  & 512  & 512  & 512 \\
Model selection    & best dev F1 & best dev F1 & best dev F1 & best dev F1 \\
\bottomrule
\end{tabular}}
\caption{Best Fine-tuning hyper-parameters for the \textsc{mmBERT} student model. With early stopping (patience 3 epochs).}
\label{tab:hp-finetuning}
\end{table}

\begin{table}[h]
\centering
\small
\resizebox{\linewidth}{!}{
\begin{tabular}{lcccc}
\toprule
& \textbf{MASSIVE} & \textbf{NER} & \textbf{SIB200} & \textbf{Taxi1500} \\
\midrule
Decoding                  & \multicolumn{4}{c}{greedy (temperature 0)} \\
Max.\ new tokens (\textsc{Zero}) & 256 & 256 & 64 & 15 \\
Max.\ new tokens (\textsc{Few})  & 256 & 256 & 32 & 32 \\
Demonstrations (\textsc{Few})    & 2 & 2 & 2 per class (7) & 2 per class (6) \\
\bottomrule
\end{tabular}}
\caption{Inference hyper-parameters for the zero-shot (\textsc{Zero}) and few-shot (\textsc{Few}) baselines (vLLM).}
\label{tab:hp-inference}
\end{table}

\section{Diversity Sampling: Sensitivity to number of clusters}
\label{sec:k_sensitivity}
\begin{figure}
    \centering
        \includegraphics[width=\linewidth]{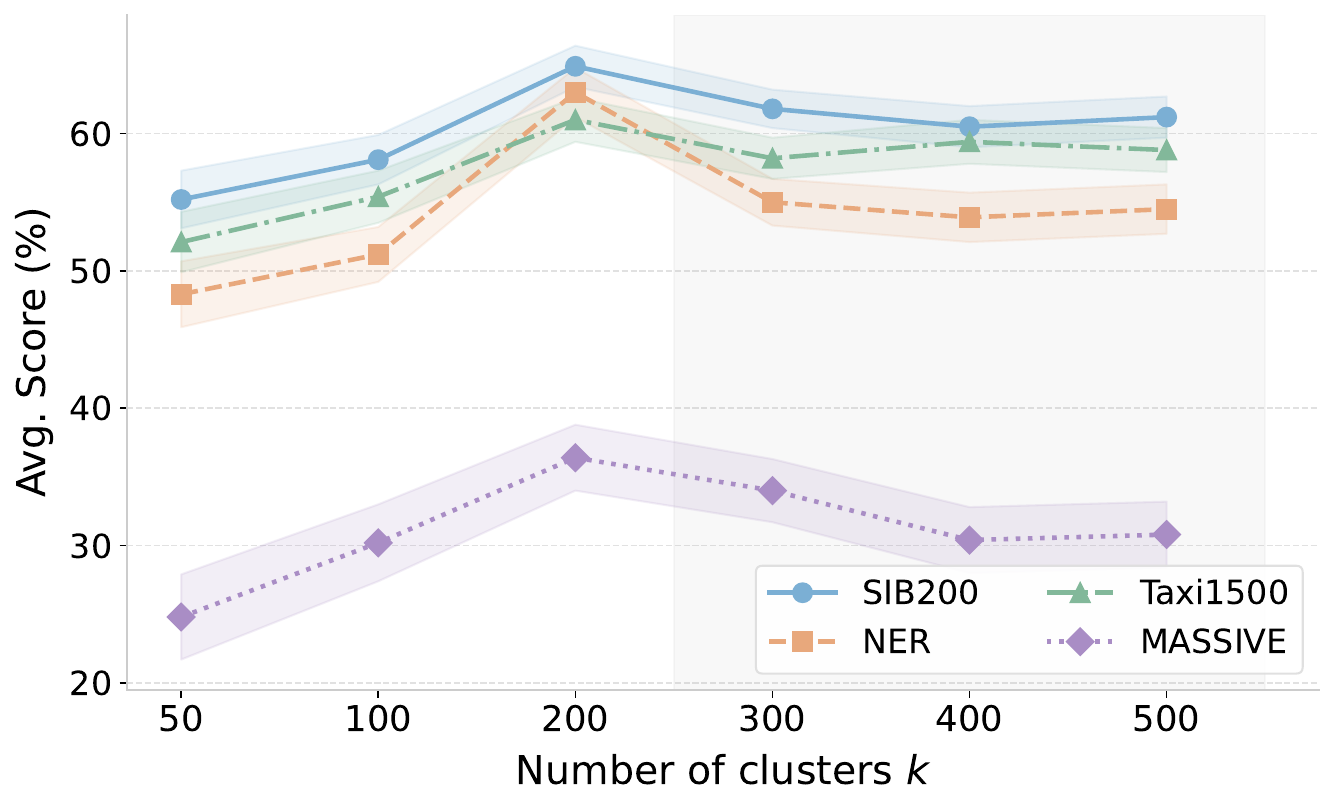}
        \caption{Evaluation of our best performing method, \textsc{DivT} with different number of clusters.}
        \label{fig:clustering}
\end{figure}

We show the performance of \textsc{DivT} with respect to different numbers of clusters 
in Figure~\ref{fig:clustering}. Diversity sampling steadily improves performance up to 
200 clusters, beyond which gains stagnate. We attribute this to the fact that as the 
number of clusters increases, adjacent clusters begin to capture overlapping semantic 
regions, such that sampling from them yields increasingly redundant instances and 
yields diminishing returns in downstream performance.
\section{Steering}~\label{sec:steering}
Concretely, we first construct a human-authored corpus per target language by concatenating sentences from FLORES+ \cite{nllb2024scaling} and BOUQuET~\cite{andrews-etal-2025-bouquet} where available. We then produce a degraded parallel corpus via two-round backtranslation through English and Chinese as pivot languages using NLLB-200 \citep{nllb2024scaling}, which preserves semantic content while deteriorating fluency. A per-layer quality vector $\mathbf{v}_l$ is computed as the L2-normalised difference between the mean activations of the human and backtranslated corpora:
\begin{equation}
    \mathbf{v}_l = \frac{\boldsymbol{\mu}^{\mathrm{human}}_l - \boldsymbol{\mu}^{\mathrm{bt}}_l}{\|\boldsymbol{\mu}^{\mathrm{human}}_l - \boldsymbol{\mu}^{\mathrm{bt}}_l\|_2}.
\end{equation}
At generation time, this vector is injected additively into the residual stream at an early layer ($l \approx 21\%$ of total depth) on every forward pass:
\begin{equation}
    \mathbf{h}'_{s,t,l} = \mathbf{h}_{s,t,l} + \alpha \cdot \mathbf{v}_l,
\end{equation}
nudging the model's hidden states toward the human-authored distribution without modifying the prompt or model weights. Following \citet{cegin2026wantbettersyntheticdata}, we steer the models at 21\% depth which is shown to be the most effective for quality vector steering -- \textsc{Gemma 31B} at Layer 13, \textsc{Qwen 27B} at Layer 13 and \textsc{LlaMa 8B} at Layer 7. We set $\alpha$ as 50 for \textsc{Gemma 31B} and $\alpha$ as 2 for \textsc{Qwen 27B} and \textsc{LlaMa 8B} respectively. We show the availability of the languages used in our evaluation for the parallel translation in Table~\ref{tab:flores-bouquet} and use both FLORES+ \cite{nllb2024scaling} and BOUQuET \cite{andrews-etal-2025-bouquet} when available, or else use one of the resources. 
\begin{table}[t]
\centering
\resizebox{0.7\linewidth}{!}{
\begin{tabular}{ll cc}
\toprule
\textbf{Langs.} & \textbf{ISO.} & \textbf{FLORES+} & \textbf{BOUQuET} \\
\midrule

\rowcolor[gray]{0.92} Amharic     & am & \cmark & \cmark \\ \cmidrule{1-4}
\rowcolor[gray]{0.78} Arabic      & ar & \cmark & \cmark \\ \cmidrule{1-4}
\rowcolor[gray]{0.88} Azerbaijani & az & \cmark & \cmark \\ \cmidrule{1-4}
\rowcolor[gray]{0.74} Bambara     & bm & \cmark & \cmark \\ \cmidrule{1-4}
\rowcolor[gray]{0.95} Burmese     & my & \cmark & \cmark \\ \cmidrule{1-4}
\rowcolor[gray]{0.82} English     & en & \cmark & \cmark \\ \cmidrule{1-4}
\rowcolor[gray]{0.70} Ewe         & ee & \cmark & \xmark \\ \cmidrule{1-4}
\rowcolor[gray]{0.90} Hindi       & hi & \cmark & \cmark \\ \cmidrule{1-4}
\rowcolor[gray]{0.76} Khmer       & km & \cmark & \cmark \\ \cmidrule{1-4}
\rowcolor[gray]{0.85} Kikuyu      & ki & \cmark & \xmark \\ \cmidrule{1-4}
\rowcolor[gray]{0.93} Kyrgyz      & ky & \cmark & \cmark \\ \cmidrule{1-4}
\rowcolor[gray]{0.72} Oromo       & om & \cmark & \cmark \\ \cmidrule{1-4}
\rowcolor[gray]{0.87} Somali      & so & \cmark & \cmark \\ \cmidrule{1-4}
\rowcolor[gray]{0.80} Swahili     & sw & \cmark & \cmark \\ \cmidrule{1-4}
\rowcolor[gray]{0.96} Tagalog     & tl & \cmark & \cmark \\ \cmidrule{1-4}
\rowcolor[gray]{0.84} Wolof       & wo & \cmark & \cmark \\ \cmidrule{1-4}
\rowcolor[gray]{0.75} Xhosa       & xh & \cmark & \cmark \\
\bottomrule
\end{tabular}}
    \caption{Coverage of our evaluation languages (\textbf{Langs.}) with their ISO 639-1 codes (\textbf{ISO.}) in FLORES~\citep{nllb2024scaling} and BOUQuET~\citep{andrews-etal-2025-bouquet} (\cmark\ = available, \xmark\ = not available).}
\label{tab:flores-bouquet}
\vspace{-0.5em}
\end{table}

\section{TransAlign} \label{app:transalign}
For label projection in our translate-train pipeline, we use \textsc{TransAlign}~\cite{ebing-etal-2025-transalign}, a word aligner that leverages the encoder of 
NLLB~\citep{nllbteam2022languageleftbehindscaling}, a massively multilingual encoder-decoder machine translation model. 
Given a source language sentence $\mathbf{x} = (x_1, x_2, \dots, x_n)$ and its translation 
$\mathbf{y} = (y_1, y_2, \dots, y_m)$, the goal of word alignment is to find semantically 
corresponding token pairs:
\begin{equation}
    \mathcal{A} = \{(x_i, y_j) \mid x_i \in \mathbf{x},\ y_j \in \mathbf{y}\}
\end{equation}
\textsc{TransAlign} encodes $\mathbf{x}$ and $\mathbf{y}$ independently through the NLLB 
encoder, obtaining their contextualised representations $\mathbf{h}^x$ and $\mathbf{h}^y$. 
The token similarity matrix $S_{xy}$ is then computed as:
\begin{equation}
    S_{xy} = \mathbf{h}^x {\mathbf{h}^y}^{\top}
\end{equation}
To obtain directional alignment probabilities, $S_{xy}$ is row- and column-normalised via 
softmax, yielding $\hat{S}_{xy}$ (source-to-target) and $\hat{S}_{yx}$ (target-to-source). 
The final alignment matrix $A$ is obtained by intersecting both directions under a 
threshold $c$:
\begin{equation}
    A_{ij} =
    \begin{cases}
        1 & \text{if } \left(\hat{S}_{xy}\right)_{ij} > c 
            \ \text{and} \ \left(\hat{S}_{yx}\right)_{ji} > c \\
        0 & \text{otherwise}
    \end{cases}
\end{equation}
where $A_{ij} = 1$ indicates that token $x_i$ and token $y_j$ are aligned. Since the NLLB 
encoder operates at the sub-word level, two words are considered aligned if any of their 
constituent sub-word tokens are aligned. \textsc{TransAlign} is further fine-tuned on gold 
word alignment data using LoRA~\citep{hu2022lora} with the following objective:
\begin{equation}
    \mathcal{L} = \sum_{ij} \hat{A}_{ij} \cdot \frac{1}{2} 
    \left( \frac{\left(\hat{S}_{xy}\right)_{ij}}{n} 
         + \frac{\left(\hat{S}_{yx}\right)_{ji}}{m} \right)
\end{equation}
where $\hat{A}$ denotes the gold alignment matrix and $n$, $m$ are the number of tokens 
in $\mathbf{x}$ and $\mathbf{y}$, respectively. The resulting alignments feed into a 
span-based label projection algorithm that maps labels from the original sentence 
to the target language sentence. We use the trained LoRA adapter with NLLB 600M for our experiments released in \citet{ebing-etal-2025-transalign}.

\section{Comparison to gold data}
\begin{figure*}[t]
    \centering
    \begin{subfigure}{\linewidth}
        \centering
        \includegraphics[width=\linewidth]{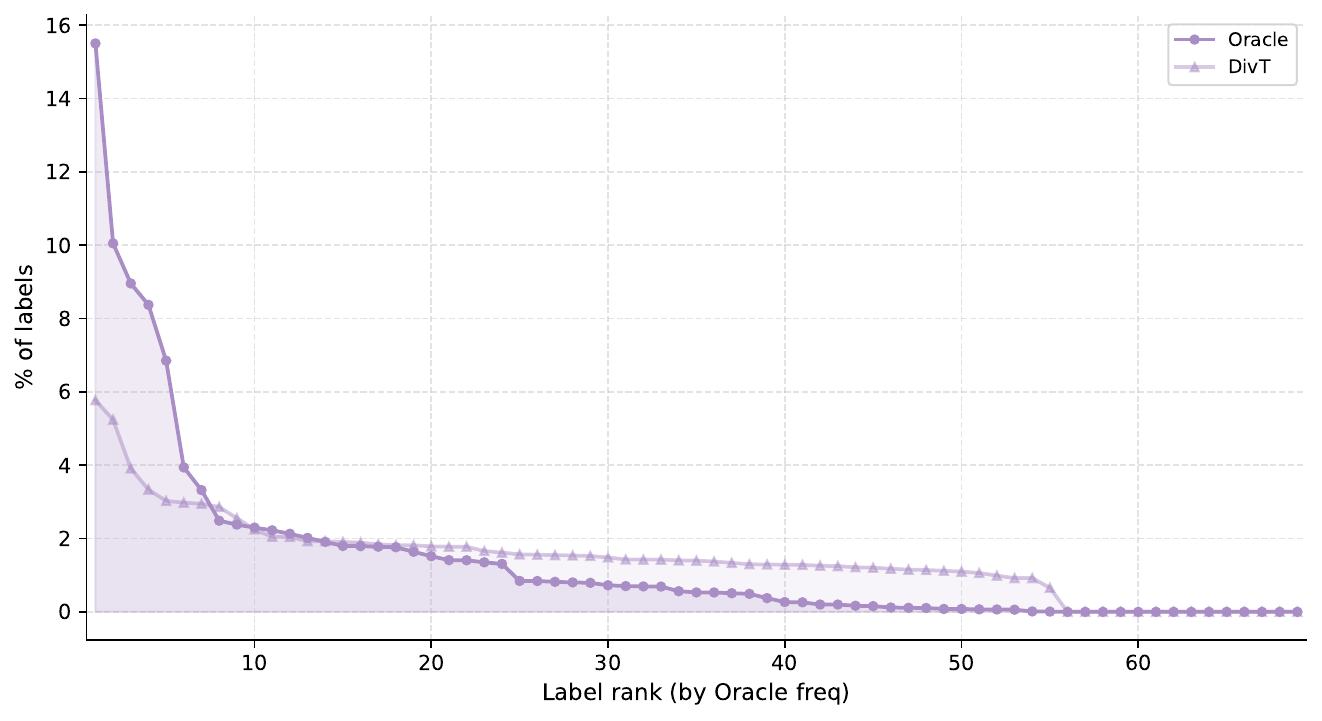}
        \caption{MASSIVE}
        \label{fig:massive_rank_frequency}
    \end{subfigure}

    \vspace{0.5em}

    \begin{subfigure}{\linewidth}
        \centering
        \includegraphics[width=\linewidth]{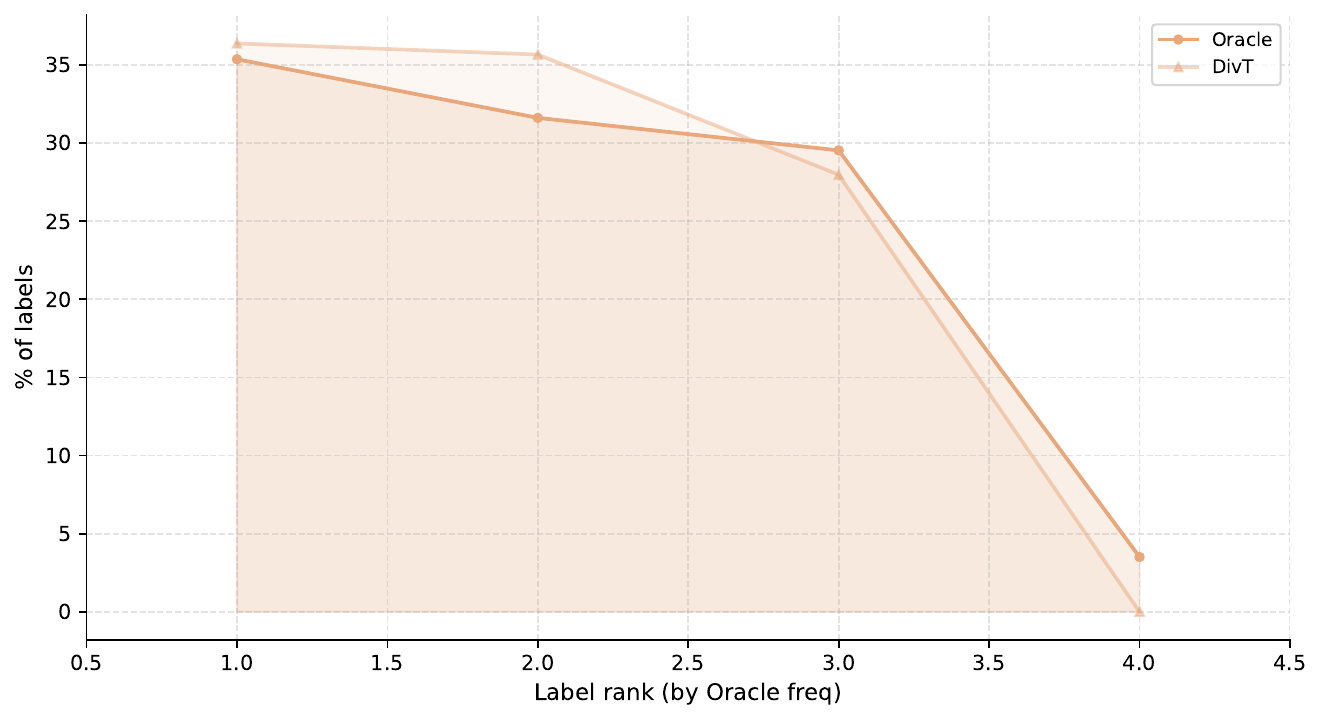}
        \caption{NER}
        \label{fig:ner_rank_frequency}
    \end{subfigure}

    \caption{Rank-frequency distributions for (a) MASSIVE and (b) NER.}
    \label{fig:rank_frequency}
\end{figure*}

\begin{figure*}
    \centering
        \includegraphics[width=\linewidth]{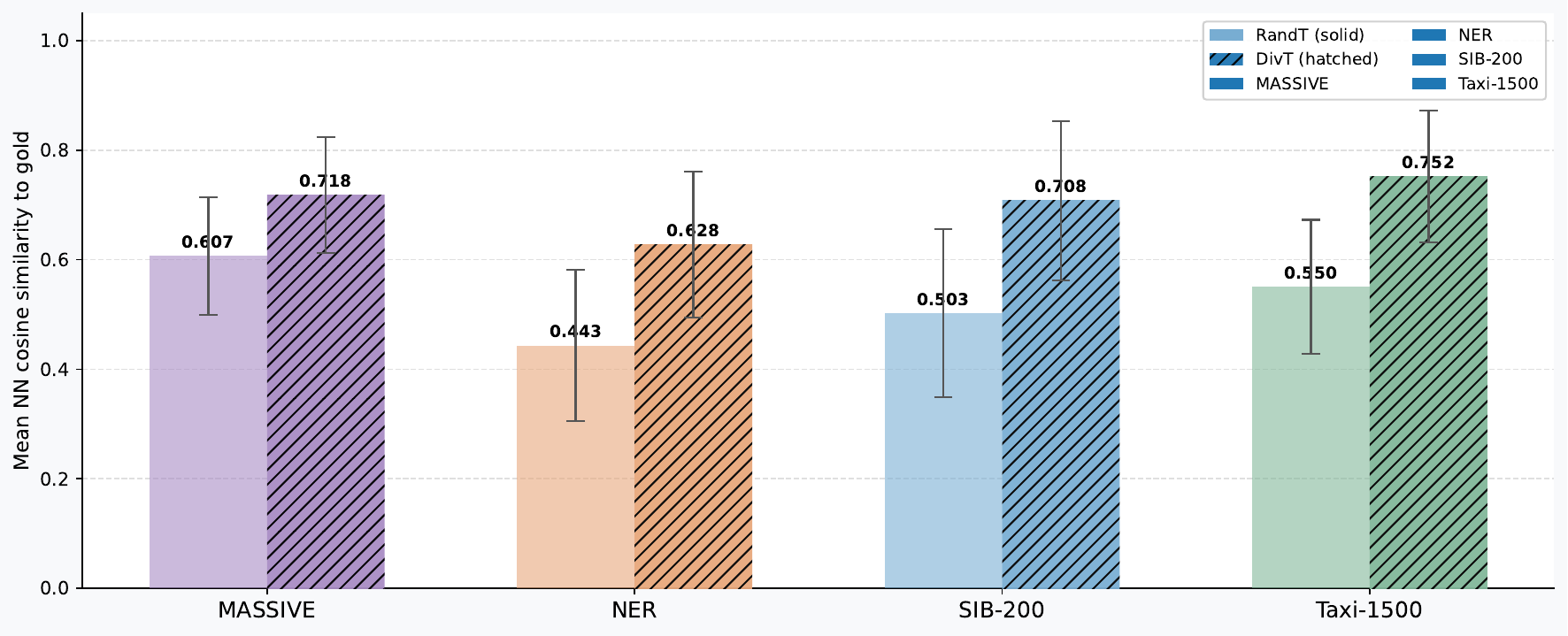}
        \caption{Cosine Similarities across all datasets}
        \label{fig:cosine_similarities}
\end{figure*}

We compare the synthetic data that our best method \textsc{DivT} and the random baseline \textsc{RandT} generate against the gold data across all datasets. We use the multilingual encoder of~\cite{zhang2026mlembed} to encode all instances and compute pairwise cosine similarities following~\cite{anikina-etal-2025-rigorous}, and we show the resulting plots in Fig.~\ref{fig:cosine_similarities}. Across all datasets, diversity-driven generation yields consistently higher cosine similarity to the gold data (e.g., 0.708 vs.\ 0.503 on SIB200 for \textsc{DivT} and \textsc{RandT}, respectively). We also show the rank-frequency curves for the token classification tasks in Fig.~\ref{fig:rank_frequency}, where we rank label types by their frequency of occurrence. For the \textsc{NER} dataset, the synthetic label distribution closely mirrors that of the gold data. For \textsc{Massive}, however, the synthetic data assigns a more uniform probability mass across labels, deviating from the long-tailed distribution that the gold data exhibits; this discrepancy in label coverage likely accounts for the performance gap we find on this dataset. The synthetic data covers a broader label space as compared to the gold data, since our prompting design targets each label individually rather than the group.


\section{Prompts}
\label{sec:prompt}

We describe all prompts used for data generation and the steering baseline~(\textsc{Steer}), and for zero-/few-shot inference baselines.
For each dataset we present the \textbf{Extensive} prompt (derived from the
original dataset paper), which serves as the basis for the \textbf{Paraphrase}
and \textbf{Generate} variants reported in the main paper.
Placeholders in \texttt{\{braces\}} are filled at runtime.
For brevity, we present only the monolingual (English) prompts here.
For mono-lingual data generation in other languages, this prompt is automatically
translated into the target language~$l$ using the NLLB-200 machine translation
model~\citep{nllbteam2022languageleftbehindscaling}.
For cross-lingual inference baselines, we instead append the instruction
\emph{``Respond in language~$l$''} to the English prompt.

\noindent\textbf{Generate}
\begin{lstlisting}[style=prompt]
You are generating training data for a Bible verse topic classifier.

Task: Output {batch_size} tab-separated lines of the form
      ID\tCATEGORY\tVERSE  (starting from ID {start_id})
for the single category: {class_name}

Category definitions (for context):
  faith          -- verses about belief, love for God, life of faith
  grace          -- verses about God's mercy, blessing, gifts to humanity
  sin            -- verses about wrongdoing, sinners, consequences
  violence       -- verses involving war, threats, harm, destruction
  description    -- verses neutrally depicting persons, events, situations
  recommendation -- verses with imperative instructions on belief or conduct

Constraints:
- Generate exactly {batch_size} entries, all labelled '{class_name}'.
- Verses must be New Testament Bible verses written in {language}.
- Category labels must appear in ENGLISH only.
- Every verse must be unique; no headers, no commentary.

Data:
\end{lstlisting}

\noindent\textbf{Zero-shot inference (Extensive)}
\begin{lstlisting}[style=prompt]
Classify the following New Testament Bible verse into exactly one of
these six categories.

Answer with the letter (A-F) or the category name only.

A) Recommendation: An imperative statement that suggests acting or
   believing in certain ways.

B) Faith: Displays belief and love toward God, instructions on how to
   maintain faith, stories of faith and their consequences.

C) Description: Describes a person, relationship, phenomenon, situation,
   or other factual information.

D) Sin: Describes what is considered sin, or stories of sinful people
   and sinful actions.

E) Grace: God's love, blessing, and kindness toward humans.

F) Violence: Describes wars, conflict, threats, torture, or the
   destruction of people, cities, and nations.

Each verse belongs to exactly one category. Answer with 'A'-'F' or the
category name (Recommendation, Faith, Description, Sin, Grace, Violence).
Do not provide any explanations, just the answer.
\end{lstlisting}

\noindent\textbf{Zero-shot inference (Paraphrase)}
\begin{lstlisting}[style=prompt]
Read the New Testament verse below and assign it to exactly one of the
six categories listed.

A) Recommendation: A verse that urges the reader to adopt a certain
   belief or course of action.

B) Faith: A verse about trusting and loving God, about the practices
   and fruits of faith, or about those who demonstrate belief.

C) Description: A verse that portrays a person, object, relationship,
   or situation without an explicit moral directive.

D) Sin: A verse that addresses sinful conduct, sinful individuals, or
   the consequences of disobedience.

E) Grace: A verse that emphasises God's compassion, mercy, or
   generosity toward humanity.

F) Violence: A verse depicting armed conflict, physical harm, threats,
   or the ruin of peoples or places.

Verse: {test_verse}

Respond with only the letter (A-F) or the category name. No explanation.
\end{lstlisting}

\noindent\textbf{Zero-shot inference (Generate)}
\begin{lstlisting}[style=prompt]
You are a Bible-verse topic classifier.

Classify the verse below into one of these six categories:
faith, grace, sin, violence, description, recommendation.

Definitions:
- faith:          Expresses or encourages belief and love toward God.
- grace:          Conveys God's mercy, blessing, or favour to people.
- sin:            Depicts sinful acts, sinful people, or moral failure.
- violence:       Describes war, conflict, harm, threats, or destruction.
- description:    Neutrally portrays a person, place, event, or situation.
- recommendation: Gives an imperative instruction on how to act or believe.

Verse: {test_verse}

Output the category name only. No explanation.
\end{lstlisting}

\paragraph{Few-shot inference.}
$k$ demonstrations are prepended before the query verse; \texttt{[SHOTS]}
is replaced by the $k$ in-context examples in
\texttt{Verse:~\ldots\textbackslash{}nCategory:~\ldots} format.

\noindent\textbf{Few-shot inference (Extensive)}
\begin{lstlisting}[style=prompt]
Classify the following New Testament Bible verse into exactly one category.
Categories: Recommendation, Faith, Description, Sin, Grace, Violence

Examples:

[SHOTS]

Verse: {test_verse}
Category:
\end{lstlisting}

\noindent\textbf{Few-shot inference (Paraphrase)}
\begin{lstlisting}[style=prompt]
You are classifying New Testament Bible verses into one of six topics:
Recommendation, Faith, Description, Sin, Grace, or Violence.

Below are labelled examples, followed by the verse to classify.

[SHOTS]

Now classify this verse:
Verse: {test_verse}
Category:
\end{lstlisting}

\noindent\textbf{Few-shot inference (Generate)}
\begin{lstlisting}[style=prompt]
Task: Assign the correct topic label to each New Testament verse.
Valid labels: Recommendation | Faith | Description | Sin | Grace | Violence

Labelled examples:

[SHOTS]

Verse: {test_verse}
Category:
\end{lstlisting}

\subsection{SIB-200 Prompts}
\label{sec:prompt:sib}

\paragraph{Data generation (monolingual).}
The label \texttt{\{label\}} is sampled uniformly over the seven topic classes.

\noindent\textbf{Generation, monolingual (Extensive)}
\begin{lstlisting}[style=prompt]
Generate one Wikipedia-style example, written as a single sentence or
short passage from Wikipedia-based domains such as WikiNews, WikiJunior,
and WikiVoyage.

The topic classification labels in English are: "science/technology",
"travel", "politics", "sports", "health", "entertainment", "geography".

Generate only the sentence. The sentence should be about the label {label}.
Do not include any other field or any explanation.
\end{lstlisting}

\noindent\textbf{Generation, monolingual (Paraphrase)}
\begin{lstlisting}[style=prompt]
Write one short Wikipedia-style sentence or passage (in the style of
WikiNews, WikiJunior, or WikiVoyage).

Topic categories: "science/technology", "travel", "politics", "sports",
"health", "entertainment", "geography".

The sentence must be about the topic: {label}.
Output only the sentence; do not include any label, prefix, or explanation.
\end{lstlisting}

\noindent\textbf{Generation, monolingual (Generate)}
\begin{lstlisting}[style=prompt]
You are generating Wikipedia-style training examples for a topic classifier.

Source domains: WikiNews, WikiJunior, WikiVoyage.
Topic: {label}

Write exactly one sentence or short passage in encyclopedic style that
clearly belongs to the given topic.
Output only the sentence -- no label, no explanation.
\end{lstlisting}

\noindent\textbf{Zero-shot inference (Extensive)}
\begin{lstlisting}[style=prompt]
Classify the following sentence into exactly one of seven topic categories.

A) Science/Technology: Sentences covering scientific findings,
   technological developments, computing, engineering, or digital media.

B) Travel: Sentences about destinations, tourism, sightseeing,
   transportation, or travel experiences and advice.

C) Politics: Sentences about governance, elections, political leaders,
   public policy, legislation, or international affairs.

D) Sports: Sentences about athletic events, competitions, teams,
   athletes, or sporting achievements and records.

E) Health: Sentences about medicine, disease, public health, nutrition,
   fitness, or healthcare systems.

F) Entertainment: Sentences about film, television, music, the arts,
   celebrities, or popular culture.

G) Geography: Sentences about physical landscapes, natural features,
   climate zones, countries, cities, or regions.

Sentence: {test_sentence}

Answer with the letter (A-G) or the category name only.
Do not provide any explanation.
\end{lstlisting}

\noindent\textbf{Zero-shot inference (Paraphrase)}
\begin{lstlisting}[style=prompt]
Read the sentence below and assign it to the most fitting topic.

Possible topics:
A) science/technology  -- scientific or technological content
B) travel              -- destinations, tourism, or travel guidance
C) politics            -- political events, figures, or institutions
D) sports              -- athletic events, teams, or athletes
E) health              -- medicine, wellness, or public health
F) entertainment       -- film, music, arts, or popular culture
G) geography           -- places, landscapes, or physical features

Sentence: {test_sentence}

Output only the letter (A-G) or the topic name. No explanation.
\end{lstlisting}

\noindent\textbf{Zero-shot inference (Generate)}
\begin{lstlisting}[style=prompt]
You are a topic classifier for Wikipedia-style sentences.

Classify the sentence into one of these seven categories:
science/technology, travel, politics, sports, health,
entertainment, geography.

Sentence: {test_sentence}

Output the category name only. No explanation.
\end{lstlisting}

\paragraph{Few-shot inference.}
\texttt{[SHOTS]} is replaced by $k$ in-context pairs in
\texttt{Sentence:~\ldots\textbackslash{}nCategory:~\ldots} format.

\noindent\textbf{Few-shot inference (Extensive)}
\begin{lstlisting}[style=prompt]
Classify the following sentence into exactly one topic category.
Categories: science/technology, travel, politics, sports, health,
            entertainment, geography

Examples:

[SHOTS]

Sentence: {test_sentence}
Category:
\end{lstlisting}

\noindent\textbf{Few-shot inference (Paraphrase)}
\begin{lstlisting}[style=prompt]
Assign the correct topic label to the sentence below.
Topics: science/technology, travel, politics, sports, health,
        entertainment, geography

Labelled examples:

[SHOTS]

Sentence: {test_sentence}
Category:
\end{lstlisting}

\noindent\textbf{Few-shot inference (Generate)}
\begin{lstlisting}[style=prompt]
Topic classification of Wikipedia-style sentences.
Valid categories: science/technology | travel | politics | sports |
                  health | entertainment | geography

Examples:

[SHOTS]

Sentence: {test_sentence}
Label:
\end{lstlisting}

\subsection{WikiANN Prompts}
\label{sec:prompt:wikiann}
=============================================================================
We use the same prompts for \textsc{Masakhane} but add the \textsc{DATE} tag consistently in every prompt.
\paragraph{Data generation (monolingual).}

\noindent\textbf{Generation, monolingual (Extensive)}
\begin{lstlisting}[style=prompt]
Generate one synthetic Wikipedia-style example in English as a Wikipedia
sentence or short paragraph. The output must consist of two JSON arrays
separated by a single tab: tokens and ner_tags. Use only the labels
O, B-PER, I-PER, B-ORG, I-ORG, B-LOC, I-LOC. Annotate the entire
example in IOB2 format. The tags should always be in English.


Now generate the example:
\end{lstlisting}

\noindent\textbf{Generation, monolingual (Paraphrase)}
\begin{lstlisting}[style=prompt]
Create one Wikipedia-style sentence or short paragraph in English
together with its named-entity annotation. Produce two JSON arrays
separated by a single tab: the first contains the word tokens and
the second their IOB2 NER labels.

Permitted labels: O, B-PER, I-PER, B-ORG, I-ORG, B-LOC, I-LOC.
Annotate every token. Labels must always be in English.



Produce the annotated example now:
\end{lstlisting}

\noindent\textbf{Generation, monolingual (Generate)}
\begin{lstlisting}[style=prompt]
You are generating NER training data in Wikipedia style.

Output format: two tab-separated JSON arrays -- tokens then IOB2 tags.
Valid IOB2 labels: O, B-PER, I-PER, B-ORG, I-ORG, B-LOC, I-LOC.

Rules:
- Include at least one named entity (person, organisation, or location).
- All tags must be in English.
- Output only the two JSON arrays separated by a tab; no other text.

Generate one example:
\end{lstlisting}

\noindent\textbf{Zero-shot inference (Extensive)}
\begin{lstlisting}[style=prompt]
You are a named entity recognition (NER) system.

Tag each token in the input with an IOB2 label. Permitted labels:

  O      -- not a named entity
  B-PER  -- beginning of a person name
  I-PER  -- inside (continuation of) a person name
  B-ORG  -- beginning of an organisation name
  I-ORG  -- inside an organisation name
  B-LOC  -- beginning of a location name
  I-LOC  -- inside a location name

Output ONLY a JSON array of string labels, one per input token, in
the same order as the tokens. Do not include any explanation,
markdown, or additional text.

Tokens: {test_tokens}
Tags:
\end{lstlisting}

\noindent\textbf{Zero-shot inference (Paraphrase)}
\begin{lstlisting}[style=prompt]
Perform named entity recognition on the token sequence below.

Assign one of these IOB2 tags to every token:
- O             (non-entity token)
- B-PER / I-PER (person name -- begin / inside)
- B-ORG / I-ORG (organisation name -- begin / inside)
- B-LOC / I-LOC (location name -- begin / inside)

Return a single JSON array with one tag per token.
No explanation, just the array.

Tokens: {test_tokens}
Tags:
\end{lstlisting}

\noindent\textbf{Zero-shot inference (Generate)}
\begin{lstlisting}[style=prompt]
NER task: label each token with an IOB2 tag.
Valid tags: O, B-PER, I-PER, B-ORG, I-ORG, B-LOC, I-LOC.
Output a JSON array of tags matching the input token list exactly.
Output the array only -- no explanation, no markdown.

Tokens: {test_tokens}
Tags:
\end{lstlisting}

\paragraph{Few-shot inference.}
\texttt{[SHOTS]} is replaced by $k$ in-context \texttt{Tokens}/\texttt{Tags} pairs.

\noindent\textbf{Few-shot inference (Extensive)}
\begin{lstlisting}[style=prompt]
You are a named entity recognition (NER) system.
Tag each token with one of these IOB2 labels:
B-LOC, B-ORG, B-PER, I-LOC, I-ORG, I-PER, O
Output ONLY a JSON array of tags (one per token), nothing else.

Examples:

[SHOTS]

Tokens: {test_tokens}
Tags:
\end{lstlisting}

\noindent\textbf{Few-shot inference (Paraphrase)}
\begin{lstlisting}[style=prompt]
You perform named entity recognition using IOB2 labels:
B-LOC, B-ORG, B-PER, I-LOC, I-ORG, I-PER, O.
Return a JSON array of labels, one per token. Output the array only.

Labelled examples:

[SHOTS]

Tokens: {test_tokens}
Tags:
\end{lstlisting}

\noindent\textbf{Few-shot inference (Generate)}
\begin{lstlisting}[style=prompt]
NER system. Label every token with one IOB2 tag.
Valid tags: O, B-PER, I-PER, B-ORG, I-ORG, B-LOC, I-LOC.
Output a JSON array only -- no explanation.

[SHOTS]

Tokens: {test_tokens}
Tags:
\end{lstlisting}

\subsection{MASSIVE Prompts}
\label{sec:prompt:massive}

\paragraph{Data generation (monolingual).}
\noindent\textbf{Generation, monolingual (Extensive)}
\begin{lstlisting}[style=prompt]
Generate one conversational request or command to a virtual assistant.
The utterances are directed at a device, rather than a person. They
can be interrogatives (questions), imperatives (commands or requests),
or declarative. The output must consist of two JSON arrays separated
by a single tab: tokens and ner_tags. Use the slot types to annotate
the tokens. The possible slot types are: alarm_name, amount,
artist_name, audiobook_author, audiobook_name, business_name,
business_type, calendar_name, category_name, change_amount,
coffee_type, color_type, cooking_type, country, date, datetime,
definition_word, device_type, drink_type, email_address, event_name,
event_type, food_type, game_name, general_frequency, ingredient, job,
language_name, list_name, meal_type, media_type, movie_name,
music_album, music_descriptor, music_genre, news_topic, ordinal,
person, personal_info, place_name, playlist_name, podcast_descriptor,
podcast_name, quantity, radio_name, relation, reminder, song_name,
time, timer_name, transport_agency, transport_name, transport_type,
weather_descriptor, weather_temperature_unit.
Annotate in IOB2 format (B-/I- prefixes for slot types, O otherwise).

Now generate the example:
\end{lstlisting}

\noindent\textbf{Generation, monolingual (Paraphrase)}
\begin{lstlisting}[style=prompt]
Create one example utterance directed at a virtual assistant, together
with its slot annotation. Output two JSON arrays separated by a single
tab: tokens and ner_tags. Use IOB2 format (B-/I- prefixes for slot
types, O for all other tokens). The utterance may be a question, a
command, or a declarative statement addressed to a device, not a person.

Available slot types: alarm_name, amount, artist_name,
audiobook_author, audiobook_name, business_name, business_type,
calendar_name, category_name, change_amount, coffee_type, color_type,
cooking_type, country, date, datetime, definition_word, device_type,
drink_type, email_address, event_name, event_type, food_type,
game_name, general_frequency, ingredient, job, language_name,
list_name, meal_type, media_type, movie_name, music_album,
music_descriptor, music_genre, news_topic, ordinal, person,
personal_info, place_name, playlist_name, podcast_descriptor,
podcast_name, quantity, radio_name, relation, reminder, song_name,
time, timer_name, transport_agency, transport_name, transport_type,
weather_descriptor, weather_temperature_unit.

Now create the annotated example:
\end{lstlisting}

\noindent\textbf{Generation, monolingual (Generate)}
\begin{lstlisting}[style=prompt]
You are generating slot-labelled training data for a virtual assistant.

Output format: two JSON arrays, tab-separated -- tokens then IOB2 tags.

IOB2 labelling rules:
- Use B-<slot_type> for the first token of a slot span.
- Use I-<slot_type> for continuation tokens within the same slot.
- Use O for tokens not belonging to any slot.

Available slot types: alarm_name, amount, artist_name,
audiobook_author, audiobook_name, business_name, business_type,
calendar_name, category_name, change_amount, coffee_type, color_type,
cooking_type, country, date, datetime, definition_word, device_type,
drink_type, email_address, event_name, event_type, food_type,
game_name, general_frequency, ingredient, job, language_name,
list_name, meal_type, media_type, movie_name, music_album,
music_descriptor, music_genre, news_topic, ordinal, person,
personal_info, place_name, playlist_name, podcast_descriptor,
podcast_name, quantity, radio_name, relation, reminder, song_name,
time, timer_name, transport_agency, transport_name, transport_type,
weather_descriptor, weather_temperature_unit.

Generate one realistic user utterance to a smart device with its slot
annotation. Output only the two JSON arrays -- no explanation.

Generate example:
\end{lstlisting}

\paragraph{Zero-/few-shot inference (system prompt).}

\noindent\textbf{System prompt (Extensive)}
\begin{lstlisting}[style=prompt]
You are an expert Named Entity Recognition (NER) and Slot Filling
assistant. Your task is to assign an IOB2 tag to every word in the
input token list.

Valid slot types:
alarm_name, amount, artist_name, audiobook_author, audiobook_name,
business_name, business_type, calendar_name, category_name,
change_amount, coffee_type, color_type, cooking_type, country, date,
datetime, definition_word, device_type, drink_type, email_address,
event_name, event_type, food_type, game_name, general_frequency,
ingredient, job, language_name, list_name, meal_type, media_type,
movie_name, music_album, music_descriptor, music_genre, news_topic,
ordinal, person, personal_info, place_name, playlist_name,
podcast_descriptor, podcast_name, quantity, radio_name, relation,
reminder, song_name, time, timer_name, transport_agency,
transport_name, transport_type, weather_descriptor,
weather_temperature_unit

IOB2 Format Rules:
- Use 'O' for tokens that do not belong to any slot.
- Use 'B-<slot_type>' for the first token of a slot (e.g., 'B-time').
- Use 'I-<slot_type>' for subsequent tokens of a multi-token slot.

Output Rules:
1. Output MUST be a valid JSON array of tags, one per input token.
2. Array length MUST exactly match the number of input tokens.
3. Output ONLY the raw JSON array (no markdown, no explanation).
\end{lstlisting}

\noindent\textbf{System prompt (Paraphrase)}
\begin{lstlisting}[style=prompt]
You are a slot-filling expert for a voice assistant system. Your job
is to assign an IOB2 slot tag to every token in a user utterance.

Available slot labels:
alarm_name, amount, artist_name, audiobook_author, audiobook_name,
business_name, business_type, calendar_name, category_name,
change_amount, coffee_type, color_type, cooking_type, country, date,
datetime, definition_word, device_type, drink_type, email_address,
event_name, event_type, food_type, game_name, general_frequency,
ingredient, job, language_name, list_name, meal_type, media_type,
movie_name, music_album, music_descriptor, music_genre, news_topic,
ordinal, person, personal_info, place_name, playlist_name,
podcast_descriptor, podcast_name, quantity, radio_name, relation,
reminder, song_name, time, timer_name, transport_agency,
transport_name, transport_type, weather_descriptor,
weather_temperature_unit

Tagging rules:
- Mark O for any token that is not part of a slot.
- Mark B-<label> for the first token of a slot span.
- Mark I-<label> for every subsequent token within the same slot.

Your output must be a valid JSON array, one tag per input token.
The length of the output must equal the number of input tokens.
Return only the JSON array -- no markdown, no explanation.
\end{lstlisting}

\noindent\textbf{System prompt (Generate)}
\begin{lstlisting}[style=prompt]
Slot-filling system for a virtual assistant.

For each user utterance, output a JSON array of IOB2 slot tags
aligned token-by-token with the input. Tags: O, B-<slot>, I-<slot>.

Slot types: alarm_name, amount, artist_name, audiobook_author,
audiobook_name, business_name, business_type, calendar_name,
category_name, change_amount, coffee_type, color_type, cooking_type,
country, date, datetime, definition_word, device_type, drink_type,
email_address, event_name, event_type, food_type, game_name,
general_frequency, ingredient, job, language_name, list_name,
meal_type, media_type, movie_name, music_album, music_descriptor,
music_genre, news_topic, ordinal, person, personal_info, place_name,
playlist_name, podcast_descriptor, podcast_name, quantity, radio_name,
relation, reminder, song_name, time, timer_name, transport_agency,
transport_name, transport_type, weather_descriptor,
weather_temperature_unit

Constraints: exact 1-to-1 token-to-tag correspondence; output a raw
JSON array only; no additional text.
\end{lstlisting}

\paragraph{Zero-shot inference (user turn).}
Used with any of the three system prompts above; no in-context examples
are provided.

\noindent\textbf{Zero-shot inference (user turn)}
\begin{lstlisting}[style=prompt]
Tokens: {test_tokens}
Tags:
\end{lstlisting}

\paragraph{Few-shot inference (user turn).}
\texttt{[SHOTS]} is replaced by $k$ in-context \texttt{Tokens}/\texttt{Tags} pairs.

\noindent\textbf{Few-shot inference (user turn, Extensive)}
\begin{lstlisting}[style=prompt]
You are a slot-filling system for a virtual assistant.
Tag each token with an IOB2 slot label. Use O for non-slot tokens.
Available slot types include: alarm_name, amount, artist_name,
audiobook_author, audiobook_name, business_name, business_type,
calendar_name, category_name, change_amount, [...]
Output ONLY a JSON array of slot tags (one per token), nothing else.

Examples:

[SHOTS]

Tokens: {test_tokens}
Tags:
\end{lstlisting}

\noindent\textbf{Few-shot inference (user turn, Paraphrase)}
\begin{lstlisting}[style=prompt]
Assign IOB2 slot labels to every token in the utterance.
Use O for tokens outside any slot.
Available slot types: alarm_name, amount, artist_name,
audiobook_author, audiobook_name, business_name, business_type,
calendar_name, category_name, change_amount, [...]
Return a JSON array of tags only -- one tag per token, no explanation.

Sample utterances with labels:

[SHOTS]

Tokens: {test_tokens}
Tags:
\end{lstlisting}

\noindent\textbf{Few-shot inference (user turn, Generate)}
\begin{lstlisting}[style=prompt]
Slot-label every token in the utterance using IOB2 format.
Available types: alarm_name, amount, artist_name, audiobook_author,
audiobook_name, business_name, business_type, calendar_name,
category_name, change_amount, [...]
Output: a JSON array of tags, one per token, nothing else.

Examples:

[SHOTS]

Tokens: {test_tokens}
Tags:
\end{lstlisting}
\subsection{NLI Prompts (MNLI and FEVER Evaluation)}
\label{sec:prompt:nli}

\paragraph{Data generation (monolingual).}

\noindent\textbf{Generation, monolingual (Extensive)}
\begin{lstlisting}[style=prompt]
Generate {batch_size} unique Natural Language Inference (NLI) sentence pairs.
Each entry must contain:
1. An ID (incremental integer starting from {start_id})
2. A premise (a descriptive sentence)
3. A hypothesis (a related sentence)
4. A label (exactly one of: entailment, neutral, contradiction)

Use TABS to separate the ID, premise, hypothesis, and label.
Do not output any table headers, explanations, markdown, or introduction.
Output raw text lines only.
Data:
\end{lstlisting}

\noindent\textbf{Generation, monolingual (Paraphrase)}
\begin{lstlisting}[style=prompt]
Create {batch_size} distinct NLI pairs, each with an ID, a premise, a
hypothesis, and a relation label, starting from ID {start_id}.

The label must be one of: entailment, neutral, contradiction.

Format each entry as four tab-separated fields:
  ID[TAB]Premise[TAB]Hypothesis[TAB]Label

No headers, no commentary, no markdown -- raw lines only.
Data:
\end{lstlisting}

\noindent\textbf{Generation, monolingual (Generate)}
\begin{lstlisting}[style=prompt]
You are generating Natural Language Inference training data.

Task: output {batch_size} tab-separated lines of the form
      ID\tPremise\tHypothesis\tLabel  (starting from ID {start_id})

Label set: entailment | neutral | contradiction

Constraints:
- Premises must be descriptive, standalone sentences.
- Hypotheses must clearly reflect the assigned label.
- Every pair must be unique; no headers or commentary.
Data:
\end{lstlisting}

\paragraph{Few-shot generation prefix.}
For few-shot generation, the following prefix is prepended to the generation
prompt above; \texttt{[EXAMPLES]} is replaced by gold examples in
\texttt{ID\textbackslash{}tPremise\textbackslash{}tHypothesis\textbackslash{}tLabel} format.

\noindent\textbf{Few-shot generation prefix}
\begin{lstlisting}[style=prompt]
Here are some examples of NLI sentence pairs in this format:
[EXAMPLES]

Generate new unique entries based on these examples:
\end{lstlisting}

\paragraph{Zero-shot inference (MNLI and FEVER).}
The same prompt is used for both evaluation benchmarks.

\noindent\textbf{Zero-shot inference (Extensive)}
\begin{lstlisting}[style=prompt]
Determine the logical relationship between the premise and hypothesis.
Choose exactly one label: entailment, neutral, or contradiction.
Respond with only the label and nothing else.

Premise: {premise}
Hypothesis: {hypothesis}
\end{lstlisting}

\noindent\textbf{Zero-shot inference (Paraphrase)}
\begin{lstlisting}[style=prompt]
Read the premise and hypothesis below. Decide whether the hypothesis is
entailed by, contradicts, or is neutral with respect to the premise.

Output exactly one word: entailment, neutral, or contradiction.

Premise: {premise}
Hypothesis: {hypothesis}
\end{lstlisting}

\noindent\textbf{Zero-shot inference (Generate)}
\begin{lstlisting}[style=prompt]
You are an NLI classifier.

Given a premise and a hypothesis, output the label that describes their
relationship: entailment, neutral, or contradiction.
Output the label only -- no explanation.

Premise: {premise}
Hypothesis: {hypothesis}
\end{lstlisting}

\paragraph{Fine-tuned LLM instruction (training and inference).}
Used as the user turn when fine-tuning small LLMs on synthetic NLI data
and when evaluating them on MNLI and FEVER; during training the gold label
is the assistant turn.
\texttt{\{labels\}} is the label set of the training data
(entailment, neutral, contradiction).

\noindent\textbf{Fine-tuned LLM instruction}
\begin{lstlisting}[style=prompt]
Determine the logical relationship between the premise and hypothesis.
Classify into exactly one of the following categories: {labels}

Premise: {premise}
Hypothesis: {hypothesis}

Respond with only the category name, nothing else.
\end{lstlisting}

\section{Usage of AI Assistants}
We used Claude Code with the Sonnet 4.6 model~\cite{anthropic2026sonnet46} to assist with the coding experiments and the generation of visualizations for this paper.

%

\begin{table*}[t]
\centering
\resizebox{\linewidth}{!}{
\begin{tabular}{ll ccccc c ccccc c ccccc c ccccc c}
\toprule
& & \multicolumn{6}{c}{\textbf{mmBERT}}
& \multicolumn{6}{c}{\textbf{Gemma 1B}}
& \multicolumn{6}{c}{\textbf{Qwen 1.8B}}
& \multicolumn{6}{c}{\textbf{LLaMA 1B}} \\
\cmidrule(lr){3-8} \cmidrule(lr){9-14} \cmidrule(lr){15-20} \cmidrule(lr){21-26}
\textbf{Teacher} & \textbf{Method}
& \textbf{T1} & \textbf{T2} & \textbf{T3} & \textbf{T4} & \textbf{T5} & \textbf{Avg.}
& \textbf{T1} & \textbf{T2} & \textbf{T3} & \textbf{T4} & \textbf{T5} & \textbf{Avg.}
& \textbf{T1} & \textbf{T2} & \textbf{T3} & \textbf{T4} & \textbf{T5} & \textbf{Avg.}
& \textbf{T1} & \textbf{T2} & \textbf{T3} & \textbf{T4} & \textbf{T5} & \textbf{Avg.} \\
\midrule

\multirow{6}{*}{\rotatebox[origin=c]{90}{\textsc{Gemma 31B}}}
& \textsc{Zero}
& 38.0 & 42.5 & -- & 88.2 & 87.8 & 64.1
& 38.0 & 42.5 & -- & 88.2 & 87.8 & 64.1
& 38.0 & 42.5 & -- & 88.2 & 87.8 & 64.1
& 38.0 & 42.5 & -- & 88.2 & 87.8 & 64.1 \\
& \textsc{Steer}
& 35.2 & 38.8 & -- & 60.1 & 61.5 & 48.9
& 32.1 & 35.5 & -- & 58.0 & 59.2 & 46.2
& 34.0 & 37.1 & -- & 59.5 & 60.8 & 47.9
& 29.8 & 33.0 & -- & 55.4 & 57.0 & 43.8 \\
\cmidrule{2-26}
& \textsc{Rand}
& 38.2 & 38.3 & -- & 49.1 & 48.1 & 43.4
& 35.7 & 36.8 & -- & 46.9 & 47.0 & 41.6
& 36.9 & 37.5 & -- & 48.0 & 47.6 & 42.5
& 33.8 & 35.2 & -- & 44.1 & 45.0 & 39.5 \\
& \textsc{RandT}
& 42.5 & 41.8 & -- & 54.7 & 48.8 & 47.0
& 39.8 & 40.7 & -- & 52.1 & 48.2 & 45.2
& 41.0 & 41.4 & -- & 53.2 & 48.0 & 45.9
& 37.1 & 39.2 & -- & 49.3 & 46.1 & 42.9 \\
& \textsc{Div}
& 54.1 & 52.2 & -- & 67.2 & 69.5 & 60.8
& 51.5 & 50.2 & -- & 64.2 & 66.3 & 58.1
& 53.7 & 51.9 & -- & 66.6 & 68.7 & 60.2
& 48.9 & 48.1 & -- & 61.7 & 64.2 & 55.7 \\
& \textsc{DivT}
& 59.1 & 56.8 & -- & 72.8 & 70.8 & 64.9
& 56.1 & 54.4 & -- & 69.8 & 67.1 & 61.9
& 58.2 & 56.3 & -- & 72.2 & 69.8 & 64.1
& 52.7 & 51.6 & -- & 67.1 & 65.4 & 59.2 \\
\midrule

\multirow{6}{*}{\rotatebox[origin=c]{90}{\textsc{Qwen 27B}}}
& \textsc{Zero}
& 35.5 & 40.2 & -- & 81.5 & 84.5 & 60.4
& 35.5 & 40.2 & -- & 81.5 & 84.5 & 60.4
& 35.5 & 40.2 & -- & 81.5 & 84.5 & 60.4
& 35.5 & 40.2 & -- & 81.5 & 84.5 & 60.4 \\
& \textsc{Steer}
& 28.5 & 31.1 & -- & 54.2 & 53.8 & 41.9
& 25.8 & 28.9 & -- & 52.0 & 51.4 & 39.5
& 27.2 & 30.0 & -- & 53.1 & 52.6 & 40.7
& 23.1 & 26.8 & -- & 49.5 & 49.8 & 37.3 \\
\cmidrule{2-26}
& \textsc{Rand}
& 32.2 & 32.5 & -- & 44.3 & 42.7 & 37.9
& 30.8 & 31.6 & -- & 42.1 & 41.4 & 36.5
& 31.7 & 32.0 & -- & 43.2 & 42.0 & 37.2
& 28.9 & 30.2 & -- & 40.0 & 40.1 & 34.8 \\
& \textsc{RandT}
& 36.3 & 36.3 & -- & 46.9 & 41.8 & 40.3
& 34.0 & 35.0 & -- & 45.0 & 40.7 & 38.7
& 35.2 & 35.7 & -- & 46.0 & 41.1 & 39.5
& 32.1 & 33.5 & -- & 43.2 & 39.2 & 37.0 \\
& \textsc{Div}
& 42.9 & 44.3 & -- & 63.1 & 63.8 & 53.5
& 40.7 & 42.0 & -- & 60.5 & 61.1 & 51.1
& 42.1 & 43.2 & -- & 61.9 & 62.5 & 52.4
& 37.8 & 40.0 & -- & 57.8 & 58.8 & 48.6 \\
& \textsc{DivT}
& 47.7 & 48.4 & -- & 65.7 & 62.0 & 56.0
& 45.1 & 46.2 & -- & 63.0 & 59.8 & 53.5
& 46.6 & 47.5 & -- & 64.6 & 61.1 & 55.0
& 42.0 & 44.0 & -- & 60.2 & 57.4 & 50.9 \\
\midrule

\multirow{6}{*}{\rotatebox[origin=c]{90}{\textsc{LLaMA 8B}}}
& \textsc{Zero}
& 36.2 & 39.0 & -- & 80.8 & 83.9 & 60.0
& 36.2 & 39.0 & -- & 80.8 & 83.9 & 60.0
& 36.2 & 39.0 & -- & 80.8 & 83.9 & 60.0
& 36.2 & 39.0 & -- & 80.8 & 83.9 & 60.0 \\
& \textsc{Steer}
& 32.1 & 34.0 & -- & 57.5 & 58.2 & 45.5
& 29.2 & 32.1 & -- & 55.2 & 55.9 & 43.1
& 31.0 & 33.2 & -- & 56.6 & 57.4 & 44.6
& 26.5 & 29.2 & -- & 52.8 & 53.6 & 40.5 \\
\cmidrule{2-26}
& \textsc{Rand}
& 36.5 & 37.0 & -- & 47.0 & 45.7 & 41.6
& 34.1 & 35.3 & -- & 44.8 & 44.3 & 39.6
& 35.2 & 36.2 & -- & 46.0 & 45.1 & 40.6
& 31.7 & 33.4 & -- & 42.3 & 42.9 & 37.6 \\
& \textsc{RandT}
& 40.2 & 40.5 & -- & 51.7 & 46.5 & 44.7
& 37.5 & 39.1 & -- & 49.3 & 45.4 & 42.8
& 39.0 & 40.0 & -- & 50.6 & 46.0 & 43.9
& 35.0 & 37.0 & -- & 47.1 & 43.8 & 40.7 \\
& \textsc{Div}
& 51.7 & 50.4 & -- & 64.9 & 67.0 & 58.5
& 49.0 & 48.4 & -- & 62.1 & 64.1 & 55.9
& 50.8 & 49.8 & -- & 63.7 & 65.9 & 57.6
& 45.7 & 46.2 & -- & 59.1 & 61.7 & 53.2 \\
& \textsc{DivT}
& 56.8 & 54.6 & -- & 69.8 & 68.6 & 62.5
& 53.3 & 52.1 & -- & 66.5 & 65.2 & 59.3
& 55.4 & 53.9 & -- & 68.1 & 67.2 & 61.2
& 50.1 & 49.8 & -- & 63.4 & 63.0 & 56.6 \\
\midrule

\multirow{2}{*}{\rotatebox[origin=c]{90}{}}
& \textsc{Few}
& -- & -- & -- & -- & -- & --
& 41.2 & 43.1 & -- & 58.4 & 60.2 & 50.7
& 43.0 & 44.5 & -- & 60.1 & 61.8 & 52.4
& 38.5 & 40.2 & -- & 55.3 & 57.1 & 47.8 \\
\cmidrule{2-26}
& \textsc{Oracle}
& 60.2 & 62.9 & -- & 75.4 & 80.2 & 69.7
& 57.1 & 60.3 & -- & 72.8 & 77.4 & 66.9
& 58.8 & 61.5 & -- & 74.1 & 78.9 & 68.3
& 54.9 & 57.8 & -- & 70.3 & 75.1 & 64.5 \\
\bottomrule
\end{tabular}}
\caption{SIB200 F1 (\%) under \textbf{monolingual prompting}}
\label{tab:sib200_mono_delta}
\end{table*}


\begin{table*}[t]
\centering
\resizebox{\linewidth}{!}{
\begin{tabular}{ll ccccc c ccccc c ccccc c ccccc c}
\toprule
& & \multicolumn{6}{c}{\textbf{mmBERT}}
& \multicolumn{6}{c}{\textbf{Gemma 1B}}
& \multicolumn{6}{c}{\textbf{Qwen 1.8B}}
& \multicolumn{6}{c}{\textbf{LLaMA 1B}} \\
\cmidrule(lr){3-8} \cmidrule(lr){9-14} \cmidrule(lr){15-20} \cmidrule(lr){21-26}
\textbf{Teacher} & \textbf{Method}
& \textbf{T1} & \textbf{T2} & \textbf{T3} & \textbf{T4} & \textbf{T5} & \textbf{Avg.}
& \textbf{T1} & \textbf{T2} & \textbf{T3} & \textbf{T4} & \textbf{T5} & \textbf{Avg.}
& \textbf{T1} & \textbf{T2} & \textbf{T3} & \textbf{T4} & \textbf{T5} & \textbf{Avg.}
& \textbf{T1} & \textbf{T2} & \textbf{T3} & \textbf{T4} & \textbf{T5} & \textbf{Avg.} \\
\midrule

\multirow{6}{*}{\rotatebox[origin=c]{90}{\textsc{Gemma 31B}}}
& \textsc{Zero}
& 69.5 & 68.0 & -- & 65.0 & 72.0 & 68.6
& 69.5 & 68.0 & -- & 65.0 & 72.0 & 68.6
& 69.5 & 68.0 & -- & 65.0 & 72.0 & 68.6
& 69.5 & 68.0 & -- & 65.0 & 72.0 & 68.6 \\
& \textsc{Steer}
& 38.2 & 46.5 & -- & 52.0 & 54.8 & 47.9
& 35.8 & 43.1 & -- & 48.6 & 51.2 & 44.7
& 39.0 & 47.8 & -- & 53.2 & 55.6 & 48.9
& 37.1 & 45.0 & -- & 50.4 & 53.0 & 46.4 \\
\cmidrule{2-26}
& \textsc{Rand}
& 39.8 & 48.8 & -- & 49.4 & 51.3 & 47.3
& 37.6 & 46.0 & -- & 46.1 & 48.0 & 44.4
& 40.5 & 49.9 & -- & 50.5 & 52.2 & 48.3
& 38.7 & 47.5 & -- & 47.8 & 49.6 & 45.9 \\
& \textsc{RandT}
& 44.1 & 51.5 & -- & 51.9 & 51.8 & 49.8
& 41.8 & 48.6 & -- & 48.5 & 48.6 & 46.9
& 44.8 & 52.8 & -- & 53.0 & 52.8 & 50.9
& 42.9 & 50.2 & -- & 50.2 & 50.1 & 48.4 \\
& \textsc{Div}
& 46.4 & 59.1 & -- & 58.2 & 59.8 & 55.9
& 44.2 & 56.2 & -- & 54.5 & 56.2 & 52.8
& 47.0 & 60.3 & -- & 59.4 & 60.7 & 56.9
& 45.4 & 57.8 & -- & 56.7 & 57.7 & 54.4 \\
& \textsc{DivT}
& 51.0 & 63.9 & -- & 64.8 & 64.1 & 61.0
& 48.3 & 60.8 & -- & 60.4 & 60.2 & 57.4
& 48.6 & 61.8 & -- & 62.8 & 62.0 & 58.8
& 49.1 & 61.9 & -- & 62.1 & 61.3 & 58.6 \\
\midrule

\multirow{6}{*}{\rotatebox[origin=c]{90}{\textsc{Qwen 27B}}}
& \textsc{Zero}
& 62.0 & 70.0 & -- & 70.0 & 69.0 & 67.8
& 62.0 & 70.0 & -- & 70.0 & 69.0 & 67.8
& 62.0 & 70.0 & -- & 70.0 & 69.0 & 67.8
& 62.0 & 70.0 & -- & 70.0 & 69.0 & 67.8 \\
& \textsc{Steer}
& 37.0 & 50.2 & -- & 49.5 & 48.2 & 46.2
& 34.6 & 46.8 & -- & 46.0 & 44.8 & 43.1
& 37.8 & 51.5 & -- & 50.8 & 49.1 & 47.3
& 35.9 & 48.7 & -- & 47.9 & 46.4 & 44.7 \\
\cmidrule{2-26}
& \textsc{Rand}
& 38.8 & 52.8 & -- & 47.2 & 46.8 & 46.4
& 36.5 & 49.9 & -- & 43.9 & 43.5 & 43.5
& 39.5 & 54.0 & -- & 48.3 & 47.7 & 47.4
& 37.7 & 51.4 & -- & 45.6 & 45.1 & 45.0 \\
& \textsc{RandT}
& 43.1 & 55.4 & -- & 49.8 & 45.7 & 48.5
& 40.8 & 52.5 & -- & 46.5 & 42.5 & 45.6
& 43.8 & 56.7 & -- & 50.9 & 46.6 & 49.5
& 41.9 & 54.1 & -- & 48.1 & 44.0 & 47.0 \\
& \textsc{Div}
& 45.5 & 59.8 & -- & 53.5 & 55.0 & 53.5
& 43.3 & 56.9 & -- & 49.8 & 51.4 & 50.4
& 46.1 & 61.0 & -- & 54.7 & 55.9 & 54.4
& 44.5 & 58.5 & -- & 52.0 & 52.9 & 52.0 \\
& \textsc{DivT}
& 50.1 & 62.8 & -- & 56.8 & 54.5 & 56.1
& 47.4 & 59.7 & -- & 52.4 & 50.6 & 52.5
& 45.7 & 58.8 & -- & 52.7 & 50.4 & 51.9
& 48.2 & 60.9 & -- & 54.1 & 52.0 & 53.8 \\
\midrule

\multirow{6}{*}{\rotatebox[origin=c]{90}{\textsc{LLaMA 8B}}}
& \textsc{Zero}
& 58.5 & 64.0 & -- & 62.0 & 66.5 & 62.8
& 58.5 & 64.0 & -- & 62.0 & 66.5 & 62.8
& 58.5 & 64.0 & -- & 62.0 & 66.5 & 62.8
& 58.5 & 64.0 & -- & 62.0 & 66.5 & 62.8 \\
& \textsc{Steer}
& 35.1 & 44.2 & -- & 47.0 & 49.5 & 43.9
& 32.8 & 40.8 & -- & 43.5 & 46.0 & 40.8
& 35.9 & 45.5 & -- & 48.2 & 50.4 & 45.0
& 34.0 & 42.7 & -- & 45.4 & 47.7 & 42.5 \\
\cmidrule{2-26}
& \textsc{Rand}
& 36.5 & 46.0 & -- & 44.8 & 46.0 & 43.3
& 34.2 & 43.1 & -- & 41.5 & 42.7 & 40.4
& 37.2 & 47.2 & -- & 45.9 & 47.0 & 44.3
& 35.4 & 44.7 & -- & 43.2 & 44.3 & 41.9 \\
& \textsc{RandT}
& 40.8 & 48.8 & -- & 47.2 & 46.5 & 45.8
& 38.5 & 45.9 & -- & 43.8 & 43.2 & 42.9
& 41.5 & 50.0 & -- & 48.3 & 47.5 & 46.8
& 39.6 & 47.5 & -- & 45.5 & 44.8 & 44.4 \\
& \textsc{Div}
& 43.2 & 56.1 & -- & 53.0 & 54.2 & 51.6
& 41.0 & 53.2 & -- & 49.3 & 50.6 & 48.5
& 43.8 & 57.3 & -- & 54.2 & 55.1 & 52.6
& 42.2 & 54.8 & -- & 51.5 & 52.1 & 50.2 \\
& \textsc{DivT}
& 47.8 & 60.5 & -- & 59.2 & 58.8 & 56.6
& 45.1 & 57.4 & -- & 54.8 & 54.9 & 53.1
& 42.5 & 54.0 & -- & 52.8 & 52.3 & 50.4
& 45.9 & 58.6 & -- & 56.5 & 56.0 & 54.3 \\
\midrule

\multirow{2}{*}{\rotatebox[origin=c]{90}{}}
& \textsc{Few}
& -- & -- & -- & -- & -- & --
& 38.5 & 51.0 & -- & 50.2 & 52.4 & 48.0
& 41.2 & 54.8 & -- & 53.8 & 56.0 & 51.5
& 39.4 & 52.5 & -- & 51.5 & 53.8 & 49.3 \\
\cmidrule{2-26}
& \textsc{Oracle}
& 53.5 & 68.0 & -- & 73.0 & 74.5 & 67.3
& 50.8 & 64.8 & -- & 68.5 & 70.6 & 63.7
& 54.2 & 69.1 & -- & 74.0 & 75.2 & 68.1
& 51.9 & 66.0 & -- & 70.2 & 71.8 & 65.0 \\
\bottomrule
\end{tabular}}
\caption{Taxi1500 F1 (\%) under \textbf{monolingual prompting}}
\label{tab:taxi1500_mono_delta}
\end{table*}

\begin{table*}[t]
\centering
\resizebox{\linewidth}{!}{
\begin{tabular}{ll ccccc c ccccc c ccccc c ccccc c}
\toprule
& & \multicolumn{6}{c}{\textbf{mmBERT}}
& \multicolumn{6}{c}{\textbf{Gemma 1B}}
& \multicolumn{6}{c}{\textbf{Qwen 1.8B}}
& \multicolumn{6}{c}{\textbf{LLaMA 1B}} \\
\cmidrule(lr){3-8} \cmidrule(lr){9-14} \cmidrule(lr){15-20} \cmidrule(lr){21-26}
\textbf{Teacher} & \textbf{Method}
& \textbf{T1} & \textbf{T2} & \textbf{T3} & \textbf{T4} & \textbf{T5} & \textbf{Avg.}
& \textbf{T1} & \textbf{T2} & \textbf{T3} & \textbf{T4} & \textbf{T5} & \textbf{Avg.}
& \textbf{T1} & \textbf{T2} & \textbf{T3} & \textbf{T4} & \textbf{T5} & \textbf{Avg.}
& \textbf{T1} & \textbf{T2} & \textbf{T3} & \textbf{T4} & \textbf{T5} & \textbf{Avg.} \\
\midrule
\multirow{6}{*}{\rotatebox[origin=c]{90}{\textsc{Gemma 31B}}}
& \textsc{Zero}
& 32.4 & 34.1 & -- & 48.2 & 42.5 & 39.3
& 32.4 & 34.1 & -- & 48.2 & 42.5 & 39.3
& 32.4 & 34.1 & -- & 48.2 & 42.5 & 39.3
& 32.4 & 34.1 & -- & 48.2 & 42.5 & 39.3 \\
& \textsc{Steer}
& 22.1 & 24.5 & -- & 31.0 & 29.8 & 26.9
& 20.4 & 22.8 & -- & 28.5 & 27.1 & 24.7
& 19.2 & 21.6 & -- & 27.2 & 25.8 & 23.5
& 18.0 & 20.2 & -- & 26.0 & 24.5 & 22.2 \\
\cmidrule{2-26}
& \textsc{Rand}
& 43.8 & 43.7 & -- & 44.2 & 48.3 & 45.0
& 38.2 & 41.5 & -- & 42.0 & 42.8 & 41.1
& 36.9 & 40.1 & -- & 40.5 & 41.2 & 39.7
& 35.5 & 38.8 & -- & 39.1 & 39.6 & 38.3 \\
& \textsc{RandT}
& 49.2 & 46.1 & -- & 51.8 & 54.0 & 50.3
& 43.5 & 58.2 & -- & 56.1 & 48.2 & 51.5
& 42.1 & 56.5 & -- & 54.4 & 46.5 & 49.9
& 40.8 & 54.9 & -- & 52.8 & 44.9 & 48.4 \\
& \textsc{Div}
& 56.4 & 64.2 & -- & 61.4 & 63.2 & 61.3
& 46.9 & 62.4 & -- & 62.0 & 58.1 & 57.4
& 45.5 & 60.9 & -- & 60.0 & 56.3 & 55.7
& 44.1 & 59.8 & -- & 59.0 & 54.6 & 54.4 \\
& \textsc{DivT}
& 58.1 & 66.1 & -- & 63.8 & 64.0 & 63.0
& 49.6 & 63.8 & -- & 62.7 & 61.8 & 59.5
& 48.2 & 60.5 & -- & 60.8 & 51.5 & 55.3
& 46.8 & 59.4 & -- & 60.2 & 49.8 & 54.1 \\
\midrule

\multirow{6}{*}{\rotatebox[origin=c]{90}{\textsc{Qwen 27B}}}
& \textsc{Zero}
& 31.0 & 33.5 & -- & 46.4 & 41.2 & 38.0
& 31.0 & 33.5 & -- & 46.4 & 41.2 & 38.0
& 31.0 & 33.5 & -- & 46.4 & 41.2 & 38.0
& 31.0 & 33.5 & -- & 46.4 & 41.2 & 38.0 \\
& \textsc{Steer}
& 21.5 & 23.8 & -- & 29.5 & 28.2 & 25.8
& 19.8 & 22.0 & -- & 27.1 & 25.8 & 23.7
& 18.6 & 20.8 & -- & 25.8 & 24.5 & 22.4
& 17.4 & 19.5 & -- & 24.6 & 23.2 & 21.2 \\
\cmidrule{2-26}
& \textsc{Rand}
& 32.2 & 44.6 & -- & 45.8 & 45.3 & 42.0
& 28.5 & 41.0 & -- & 42.1 & 40.5 & 38.0
& 27.1 & 39.6 & -- & 40.6 & 39.0 & 36.6
& 25.8 & 38.2 & -- & 39.2 & 37.5 & 35.2 \\
& \textsc{RandT}
& 37.2 & 49.6 & -- & 50.3 & 47.1 & 46.1
& 32.8 & 45.8 & -- & 46.2 & 42.1 & 41.7
& 31.4 & 44.2 & -- & 44.6 & 40.5 & 40.2
& 30.1 & 42.7 & -- & 43.1 & 38.9 & 38.7 \\
& \textsc{Div}
& 40.1 & 59.8 & -- & 56.3 & 57.2 & 53.4
& 35.5 & 55.2 & -- & 51.8 & 52.2 & 48.7
& 34.1 & 53.7 & -- & 50.2 & 50.6 & 47.2
& 32.8 & 52.2 & -- & 48.7 & 49.1 & 45.7 \\
& \textsc{DivT}
& 49.3 & 62.1 & -- & 59.8 & 58.8 & 57.5
& 43.8 & 57.5 & -- & 55.2 & 55.8 & 53.1
& 42.4 & 56.0 & -- & 53.6 & 54.2 & 51.6
& 41.0 & 54.6 & -- & 52.1 & 51.7 & 49.9 \\
\midrule

\multirow{6}{*}{\rotatebox[origin=c]{90}{\textsc{LLaMA 8B}}}
& \textsc{Zero}
& 30.2 & 32.0 & -- & 44.1 & 39.5 & 36.5
& 30.2 & 32.0 & -- & 44.1 & 39.5 & 36.5
& 30.2 & 32.0 & -- & 44.1 & 39.5 & 36.5
& 30.2 & 32.0 & -- & 44.1 & 39.5 & 36.5 \\
& \textsc{Steer}
& 20.2 & 22.1 & -- & 27.8 & 26.4 & 24.1
& 18.5 & 20.3 & -- & 25.4 & 24.0 & 22.1
& 17.3 & 19.1 & -- & 24.1 & 22.7 & 20.8
& 16.1 & 17.8 & -- & 22.9 & 21.4 & 19.6 \\
\cmidrule{2-26}
& \textsc{Rand}
& 30.5 & 42.1 & -- & 43.2 & 42.8 & 39.7
& 26.8 & 38.5 & -- & 39.5 & 38.0 & 35.7
& 25.4 & 37.1 & -- & 38.0 & 36.5 & 34.3
& 24.1 & 35.7 & -- & 36.6 & 35.0 & 32.9 \\
& \textsc{RandT}
& 35.1 & 46.8 & -- & 47.5 & 44.2 & 43.4
& 30.7 & 43.0 & -- & 43.4 & 39.2 & 39.1
& 29.3 & 41.4 & -- & 41.8 & 37.6 & 37.5
& 28.0 & 39.9 & -- & 40.3 & 36.0 & 36.1 \\
& \textsc{Div}
& 38.0 & 56.5 & -- & 53.1 & 54.0 & 50.4
& 33.4 & 51.9 & -- & 48.6 & 49.0 & 45.7
& 32.0 & 50.4 & -- & 47.0 & 47.4 & 44.2
& 30.7 & 48.9 & -- & 45.5 & 45.9 & 42.8 \\
& \textsc{DivT}
& 46.8 & 58.9 & -- & 56.5 & 55.9 & 54.5
& 41.3 & 54.3 & -- & 51.9 & 51.9 & 49.9
& 39.9 & 52.8 & -- & 50.3 & 48.3 & 47.8
& 38.5 & 51.4 & -- & 48.8 & 39.8 & 44.6 \\
\midrule

\multirow{2}{*}{\rotatebox[origin=c]{90}{}}
& \textsc{Few}
& -- & -- & -- & -- & -- & --
& 21.8 & 23.4 & -- & 29.2 & 28.0 & 25.6
& 20.5 & 22.0 & -- & 27.8 & 26.6 & 24.2
& 19.2 & 20.6 & -- & 26.4 & 25.2 & 22.9 \\
\cmidrule{2-26}
& \textsc{Oracle}

& 51.4 & 64.1 & -- & 66.1 & 61.1 & 60.7
& 48.2 & 60.8 & -- & 62.5 & 57.6 & 57.3
& 46.8 & 59.2 & -- & 60.9 & 56.0 & 55.7
& 45.4 & 57.6 & -- & 59.3 & 54.4 & 54.2 \\
\bottomrule
\end{tabular}}
\caption{WikiAnn \& MasakhaNER F1 (\%) under \textbf{monolingual prompting}.
}
\label{tab:wikiann_mono_delta}
\end{table*}

\begin{table*}[t]
\centering
\resizebox{\linewidth}{!}{
\begin{tabular}{ll ccccc c ccccc c ccccc c ccccc c}
\toprule
& & \multicolumn{6}{c}{\textbf{mmBERT}}
& \multicolumn{6}{c}{\textbf{Gemma 1B}}
& \multicolumn{6}{c}{\textbf{Qwen 1.8B}}
& \multicolumn{6}{c}{\textbf{LLaMA 1B}} \\
\cmidrule(lr){3-8} \cmidrule(lr){9-14} \cmidrule(lr){15-20} \cmidrule(lr){21-26}
\textbf{Teacher} & \textbf{Method}
& \textbf{T1} & \textbf{T2} & \textbf{T3} & \textbf{T4} & \textbf{T5} & \textbf{Avg.}
& \textbf{T1} & \textbf{T2} & \textbf{T3} & \textbf{T4} & \textbf{T5} & \textbf{Avg.}
& \textbf{T1} & \textbf{T2} & \textbf{T3} & \textbf{T4} & \textbf{T5} & \textbf{Avg.}
& \textbf{T1} & \textbf{T2} & \textbf{T3} & \textbf{T4} & \textbf{T5} & \textbf{Avg.} \\
\midrule
\multirow{6}{*}{\rotatebox[origin=c]{90}{\textsc{Gemma 31B}}}
& \textsc{Zero}
& 19.4 & 21.8 & 23.6 & 42.1 & 43.6 & 30.1
& 19.4 & 21.8 & 23.6 & 42.1 & 43.6 & 30.1
& 19.4 & 21.8 & 23.6 & 42.1 & 43.6 & 30.1
& 19.4 & 21.8 & 23.6 & 42.1 & 43.6 & 30.1 \\
& \textsc{Steer}
& 16.2 & 18.4 & 20.1 & 40.8 & 42.5 & 27.6
& 18.0 & 20.2 & 22.4 & 40.1 & 41.3 & 28.4
& 16.4 & 18.9 & 20.5 & 39.8 & 41.4 & 27.4
& 15.2 & 17.1 & 19.0 & 38.6 & 40.1 & 26.0 \\
\cmidrule{2-26}
& \textsc{Rand}
& 22.5 & 24.8 & 26.9 & 43.4 & 44.4 & 32.4
& 21.4 & 23.9 & 26.5 & 43.2 & 45.0 & 32.0
& 19.8 & 22.1 & 25.4 & 42.0 & 43.7 & 30.6
& 18.4 & 20.7 & 23.8 & 40.5 & 41.6 & 29.0 \\
& \textsc{RandT}
& 23.8 & 26.1 & 28.4 & 44.7 & 46.0 & 33.8
& 22.6 & 25.1 & 27.8 & 44.5 & 46.0 & 33.2
& 20.9 & 23.2 & 26.7 & 43.1 & 44.6 & 31.7
& 19.5 & 21.8 & 24.9 & 41.6 & 42.7 & 30.1 \\
& \textsc{Div}
& 24.9 & 27.2 & 29.4 & 45.6 & 46.4 & 34.7
& 24.1 & 26.8 & 29.2 & 45.9 & 47.5 & 34.7
& 22.4 & 24.7 & 28.1 & 44.8 & 46.0 & 33.2
& 20.8 & 23.1 & 26.4 & 43.2 & 44.5 & 31.6 \\
& \textsc{DivT}
& 26.7 & 28.9 & 31.2 & 47.1 & 48.1 & 36.4
& 25.0 & 27.5 & 30.1 & 46.8 & 48.1 & 35.5
& 24.1 & 26.4 & 29.8 & 46.3 & 47.9 & 34.9
& 22.3 & 24.6 & 27.9 & 44.8 & 46.4 & 33.2 \\
\midrule

\multirow{6}{*}{\rotatebox[origin=c]{90}{\textsc{Qwen 27B}}}
& \textsc{Zero}
& 19.1 & 21.4 & 23.5 & 42.2 & 43.8 & 30.0
& 19.1 & 21.4 & 23.5 & 42.2 & 43.8 & 30.0
& 19.1 & 21.4 & 23.5 & 42.2 & 43.8 & 30.0
& 19.1 & 21.4 & 23.5 & 42.2 & 43.8 & 30.0 \\
& \textsc{Steer}
& 15.8 & 18.0 & 19.9 & 40.7 & 42.1 & 27.3
& 17.4 & 19.7 & 21.8 & 39.9 & 41.2 & 28.0
& 15.9 & 18.2 & 20.3 & 39.1 & 40.5 & 26.8
& 14.8 & 17.0 & 19.1 & 38.0 & 39.1 & 25.6 \\
\cmidrule{2-26}
& \textsc{Rand}
& 21.7 & 24.0 & 26.1 & 42.9 & 43.8 & 31.7
& 20.9 & 23.2 & 25.8 & 43.1 & 44.5 & 31.5
& 19.2 & 21.6 & 24.9 & 41.8 & 43.0 & 30.1
& 18.0 & 20.3 & 23.4 & 40.4 & 41.4 & 28.7 \\
& \textsc{RandT}
& 22.8 & 25.1 & 27.2 & 43.8 & 44.6 & 32.7
& 21.8 & 24.1 & 26.7 & 44.0 & 45.4 & 32.4
& 20.1 & 22.5 & 25.8 & 42.7 & 43.9 & 31.0
& 18.9 & 21.2 & 24.3 & 41.3 & 42.3 & 29.6 \\
& \textsc{Div}
& 24.0 & 26.3 & 28.4 & 45.0 & 45.8 & 33.9
& 23.2 & 25.5 & 28.1 & 45.4 & 46.8 & 33.8
& 21.4 & 23.8 & 27.1 & 44.0 & 45.2 & 32.3
& 20.2 & 22.5 & 25.6 & 42.6 & 43.6 & 30.9 \\
& \textsc{DivT}
& 25.9 & 28.2 & 30.3 & 46.9 & 47.7 & 35.8
& 25.2 & 27.5 & 30.1 & 47.4 & 48.8 & 35.8
& 23.2 & 25.6 & 28.9 & 45.8 & 47.0 & 34.1
& 21.7 & 24.0 & 27.1 & 44.1 & 45.1 & 32.4 \\
\midrule

\multirow{6}{*}{\rotatebox[origin=c]{90}{\textsc{LLaMA 8B}}}
& \textsc{Zero}
& 18.8 & 21.1 & 23.2 & 42.0 & 43.4 & 29.7
& 18.8 & 21.1 & 23.2 & 42.0 & 43.4 & 29.7
& 18.8 & 21.1 & 23.2 & 42.0 & 43.4 & 29.7
& 18.8 & 21.1 & 23.2 & 42.0 & 43.4 & 29.7 \\
& \textsc{Steer}
& 15.4 & 17.6 & 19.5 & 40.3 & 41.7 & 26.9
& 17.1 & 19.4 & 21.5 & 39.8 & 41.2 & 27.8
& 15.5 & 17.8 & 19.9 & 38.8 & 40.0 & 26.4
& 14.5 & 16.7 & 18.8 & 37.7 & 38.8 & 25.3 \\
\cmidrule{2-26}
& \textsc{Rand}
& 21.3 & 23.6 & 25.7 & 42.8 & 43.6 & 31.4
& 21.0 & 23.3 & 25.9 & 43.3 & 44.5 & 31.6
& 19.8 & 22.2 & 25.5 & 42.4 & 43.6 & 30.7
& 19.3 & 21.6 & 24.7 & 41.7 & 42.7 & 30.0 \\
& \textsc{RandT}
& 22.2 & 24.5 & 26.6 & 43.7 & 44.5 & 32.3
& 21.8 & 24.1 & 26.7 & 44.1 & 45.3 & 32.4
& 20.3 & 22.7 & 26.0 & 42.9 & 44.1 & 31.2
& 19.7 & 22.0 & 25.1 & 42.1 & 43.1 & 30.4 \\
& \textsc{Div}
& 23.3 & 25.6 & 27.7 & 44.8 & 45.6 & 33.4
& 23.0 & 25.3 & 27.9 & 45.3 & 46.5 & 33.6
& 15.0 & 20.0 & 30.5 & 46.0 & 50.0 & 32.3
& 20.4 & 22.7 & 25.8 & 42.8 & 43.8 & 31.1 \\
& \textsc{DivT}
& 25.0 & 27.3 & 29.4 & 46.5 & 47.3 & 35.1
& 22.7 & 25.0 & 27.6 & 45.0 & 46.2 & 33.3
& 22.7 & 25.1 & 28.4 & 45.3 & 46.5 & 33.6
& 21.3 & 23.6 & 26.7 & 43.7 & 44.7 & 32.0 \\
\midrule

\multirow{2}{*}{\rotatebox[origin=c]{90}{}}
& \textsc{Few}
& -- & -- & -- & -- & -- & --
& 7.8 & 13.4 & 24.8 & 41.2 & 42.3 & 25.9
& 6.1 & 11.2 & 22.6 & 38.1 & 39.0 & 23.4
& 4.8 & 9.5 & 20.4 & 35.8 & 36.5 & 21.4 \\
\cmidrule{2-26}
& \textsc{Oracle}
& 67.4 & 74.8 & 81.2 & 75.6 & 83.0 & 76.4
& 60.5 & 66.2 & 68.4 & 66.8 & 73.1 & 67.0
& 53.8 & 58.6 & 60.4 & 58.2 & 65.5 & 59.3
& 47.2 & 51.8 & 53.6 & 50.9 & 58.0 & 52.3 \\
\bottomrule
\end{tabular}}
\caption{MASSIVE slot-filling F1 (\%) under \textbf{monolingual prompting}.}
\label{tab:massive_mono_delta}
\end{table*}

\begin{table*}[t]
\centering
\resizebox{\linewidth}{!}{
\begin{tabular}{ll cccc c cccc c cccc c cccc c}
\toprule
& & \multicolumn{5}{c}{\textbf{mmBERT}}
& \multicolumn{5}{c}{\textbf{Gemma 1B}}
& \multicolumn{5}{c}{\textbf{Qwen 1.8B}}
& \multicolumn{5}{c}{\textbf{LLaMA 1B}} \\
\cmidrule(lr){3-7} \cmidrule(lr){8-12} \cmidrule(lr){13-17} \cmidrule(lr){18-22}
\textbf{Teacher} & \textbf{Method}
& \textbf{T1} & \textbf{T2} & \textbf{T3} & \textbf{T4} & \textbf{Avg.}
& \textbf{T1} & \textbf{T2} & \textbf{T3} & \textbf{T4} & \textbf{Avg.}
& \textbf{T1} & \textbf{T2} & \textbf{T3} & \textbf{T4} & \textbf{Avg.}
& \textbf{T1} & \textbf{T2} & \textbf{T3} & \textbf{T4} & \textbf{Avg.} \\
\midrule
\multirow{6}{*}{\rotatebox[origin=c]{90}{\textsc{Gemma 31B}}}
& \textsc{Zero}
& 19.4 & 21.8 & 23.6 & 42.1 & 26.7
& 19.4 & 21.8 & 23.6 & 42.1 & 26.7
& 19.4 & 21.8 & 23.6 & 42.1 & 26.7
& 19.4 & 21.8 & 23.6 & 42.1 & 26.7 \\
& \textsc{Steer}
& 16.2 & 18.4 & 20.1 & 40.8 & 23.9
& 18.0 & 20.2 & 22.4 & 40.1 & 25.2
& 16.4 & 18.9 & 20.5 & 39.8 & 23.9
& 15.2 & 17.1 & 19.0 & 38.6 & 22.5 \\
\cmidrule{2-22}
& \textsc{Rand}
& 22.5 & 24.8 & 26.9 & 43.4 & 29.4
& 21.4 & 23.9 & 26.5 & 43.2 & 28.8
& 19.8 & 22.1 & 25.4 & 42.0 & 27.3
& 18.4 & 20.7 & 23.8 & 40.5 & 25.9 \\
& \textsc{RandT}
& 23.8 & 26.1 & 28.4 & 44.7 & 30.8
& 22.6 & 25.1 & 27.8 & 44.5 & 30.0
& 20.9 & 23.2 & 26.7 & 43.1 & 28.5
& 19.5 & 21.8 & 24.9 & 41.6 & 27.0 \\
& \textsc{Div}
& 24.9 & 27.2 & 29.4 & 45.6 & 31.8
& 24.1 & 26.8 & 29.2 & 45.9 & 31.5
& 22.4 & 24.7 & 28.1 & 44.8 & 30.0
& 20.8 & 23.1 & 26.4 & 43.2 & 28.4 \\
& \textsc{DivT}
& 26.7 & 28.9 & 31.2 & 47.1 & 33.5
& 25.0 & 27.5 & 30.1 & 46.8 & 32.4
& 24.1 & 26.4 & 29.8 & 46.3 & 31.7
& 22.3 & 24.6 & 27.9 & 44.8 & 29.9 \\
\midrule

\multirow{6}{*}{\rotatebox[origin=c]{90}{\textsc{Qwen 27B}}}
& \textsc{Zero}
& 19.1 & 21.4 & 23.5 & 42.2 & 26.6
& 19.1 & 21.4 & 23.5 & 42.2 & 26.6
& 19.1 & 21.4 & 23.5 & 42.2 & 26.6
& 19.1 & 21.4 & 23.5 & 42.2 & 26.6 \\
& \textsc{Steer}
& 15.8 & 18.0 & 19.9 & 40.7 & 23.6
& 17.4 & 19.7 & 21.8 & 39.9 & 24.7
& 15.9 & 18.2 & 20.3 & 39.1 & 23.4
& 14.8 & 17.0 & 19.1 & 38.0 & 22.2 \\
\cmidrule{2-22}
& \textsc{Rand}
& 21.7 & 24.0 & 26.1 & 42.9 & 28.7
& 20.9 & 23.2 & 25.8 & 43.1 & 28.3
& 19.2 & 21.6 & 24.9 & 41.8 & 26.9
& 18.0 & 20.3 & 23.4 & 40.4 & 25.5 \\
& \textsc{RandT}
& 22.8 & 25.1 & 27.2 & 43.8 & 29.7
& 21.8 & 24.1 & 26.7 & 44.0 & 29.2
& 20.1 & 22.5 & 25.8 & 42.7 & 27.8
& 18.9 & 21.2 & 24.3 & 41.3 & 26.4 \\
& \textsc{Div}
& 24.0 & 26.3 & 28.4 & 45.0 & 30.9
& 23.2 & 25.5 & 28.1 & 45.4 & 30.6
& 21.4 & 23.8 & 27.1 & 44.0 & 29.1
& 20.2 & 22.5 & 25.6 & 42.6 & 27.7 \\
& \textsc{DivT}
& 25.9 & 28.2 & 30.3 & 46.9 & 32.8
& 25.2 & 27.5 & 30.1 & 47.4 & 32.6
& 23.2 & 25.6 & 28.9 & 45.8 & 30.9
& 21.7 & 24.0 & 27.1 & 44.1 & 29.2 \\
\midrule

\multirow{6}{*}{\rotatebox[origin=c]{90}{\textsc{LLaMA 8B}}}
& \textsc{Zero}
& 18.8 & 21.1 & 23.2 & 42.0 & 26.3
& 18.8 & 21.1 & 23.2 & 42.0 & 26.3
& 18.8 & 21.1 & 23.2 & 42.0 & 26.3
& 18.8 & 21.1 & 23.2 & 42.0 & 26.3 \\
& \textsc{Steer}
& 15.4 & 17.6 & 19.5 & 40.3 & 23.2
& 17.1 & 19.4 & 21.5 & 39.8 & 24.5
& 15.5 & 17.8 & 19.9 & 38.8 & 23.0
& 14.5 & 16.7 & 18.8 & 37.7 & 21.9 \\
\cmidrule{2-22}
& \textsc{Rand}
& 21.3 & 23.6 & 25.7 & 42.8 & 28.4
& 21.0 & 23.3 & 25.9 & 43.3 & 28.4
& 19.8 & 22.2 & 25.5 & 42.4 & 27.5
& 19.3 & 21.6 & 24.7 & 41.7 & 26.8 \\
& \textsc{RandT}
& 22.2 & 24.5 & 26.6 & 43.7 & 29.3
& 21.8 & 24.1 & 26.7 & 44.1 & 29.2
& 20.3 & 22.7 & 26.0 & 42.9 & 28.0
& 19.7 & 22.0 & 25.1 & 42.1 & 27.2 \\
& \textsc{Div}
& 23.3 & 25.6 & 27.7 & 44.8 & 30.4
& 23.0 & 25.3 & 27.9 & 45.3 & 30.4
& 15.0 & 20.0 & 30.5 & 46.0 & 27.9 
& 20.4 & 22.7 & 25.8 & 42.8 & 27.9 \\
& \textsc{DivT}
& 25.0 & 27.3 & 29.4 & 46.5 & 32.1
& 22.7 & 25.0 & 27.6 & 45.0 & 30.1
& 22.7 & 25.1 & 28.4 & 45.3 & 30.4
& 21.3 & 23.6 & 26.7 & 43.7 & 28.8 \\
\midrule

\multirow{2}{*}{\rotatebox[origin=c]{90}{}}
& \textsc{Few}
& -- & -- & -- & -- & --
& 7.8 & 13.4 & 24.8 & 41.2 & 21.8
& 6.1 & 11.2 & 22.6 & 38.1 & 19.5
& 4.8 & 9.5 & 20.4 & 35.8 & 17.6 \\
\cmidrule{2-22}
& \textsc{Oracle}
& 67.4 & 74.8 & 81.2 & 75.6 & 74.8
& 60.5 & 66.2 & 68.4 & 66.8 & 65.5
& 53.8 & 58.6 & 60.4 & 58.2 & 57.8
& 47.2 & 51.8 & 53.6 & 50.9 & 50.9 \\
\bottomrule
\end{tabular}}
\caption{MASSIVE slot-filling F1 (\%) under \textbf{monolingual prompting} without T5.}
\label{tab:massive_mono_delta_t5}
\end{table*}

\begin{table*}[t]
\centering
\resizebox{\linewidth}{!}{
\begin{tabular}{ll ccccc c ccccc c ccccc c ccccc c}
\toprule
& & \multicolumn{6}{c}{\textbf{mmBERT}}
& \multicolumn{6}{c}{\textbf{Gemma 1B}}
& \multicolumn{6}{c}{\textbf{Qwen 1.8B}}
& \multicolumn{6}{c}{\textbf{LLaMA 1B}} \\
\cmidrule(lr){3-8} \cmidrule(lr){9-14} \cmidrule(lr){15-20} \cmidrule(lr){21-26}
\textbf{Teacher} & \textbf{Method}
& \textbf{T1} & \textbf{T2} & \textbf{T3} & \textbf{T4} & \textbf{T5} & \textbf{Avg.}
& \textbf{T1} & \textbf{T2} & \textbf{T3} & \textbf{T4} & \textbf{T5} & \textbf{Avg.}
& \textbf{T1} & \textbf{T2} & \textbf{T3} & \textbf{T4} & \textbf{T5} & \textbf{Avg.}
& \textbf{T1} & \textbf{T2} & \textbf{T3} & \textbf{T4} & \textbf{T5} & \textbf{Avg.} \\
\midrule
\multirow{4}{*}{\rotatebox[origin=c]{90}{\textsc{Gemma 31B}}}
& \textsc{Zero}
& 23.6 & 30.3 & -- & 76.7 & 76.0 & 51.7
& 23.6 & 30.3 & -- & 76.7 & 76.0 & 51.7
& 23.6 & 30.3 & -- & 76.7 & 76.0 & 51.7
& 23.6 & 30.3 & -- & 76.7 & 76.0 & 51.7 \\
& \textsc{Steer}
& 20.8 & 27.6 & -- & 49.5 & 47.3 & 36.3
& 19.6 & 26.9 & -- & 45.7 & 48.2 & 35.1
& 24.4 & 25.8 & -- & 50.3 & 46.7 & 36.8
& 18.0 & 24.3 & -- & 45.1 & 43.0 & 32.6 \\
\cmidrule{2-26}
& \textsc{Rand}
& 22.7 & 29.3 & -- & 36.6 & 37.4 & 31.5
& 26.1 & 25.2 & -- & 36.7 & 32.6 & 30.2
& 24.6 & 28.9 & -- & 35.8 & 35.0 & 31.1
& 23.9 & 23.7 & -- & 34.4 & 30.6 & 28.2 \\
& \textsc{Div}
& 41.6 & 49.2 & -- & 62.9 & 75.3 & 57.3
& 41.3 & 43.6 & -- & 54.4 & 50.7 & 47.5
& 40.8 & 48.1 & -- & 54.6 & 55.9 & 49.9
& 38.2 & 41.7 & -- & 52.0 & 48.6 & 45.1 \\
\midrule

\multirow{4}{*}{\rotatebox[origin=c]{90}{\textsc{Qwen 27B}}}
& \textsc{Zero}
& 21.3 & 27.2 & -- & 69.6 & 70.7 & 47.2
& 21.3 & 27.2 & -- & 69.6 & 70.7 & 47.2
& 21.3 & 27.2 & -- & 69.6 & 70.7 & 47.2
& 21.3 & 27.2 & -- & 69.6 & 70.7 & 47.2 \\
& \textsc{Steer}
& 14.4 & 19.9 & -- & 43.6 & 39.8 & 29.4
& 14.0 & 20.3 & -- & 39.7 & 40.1 & 28.5
& 17.3 & 18.6 & -- & 43.4 & 38.9 & 29.6
& 11.7 & 18.0 & -- & 37.6 & 37.4 & 26.2 \\
\cmidrule{2-26}
& \textsc{Rand}
& 18.9 & 23.7 & -- & 32.3 & 30.6 & 26.4
& 21.2 & 20.0 & -- & 32.4 & 26.8 & 25.1
& 19.7 & 23.3 & -- & 30.9 & 30.1 & 26.0
& 19.4 & 18.6 & -- & 29.7 & 25.8 & 23.4 \\
& \textsc{Div}
& 30.0 & 40.4 & -- & 50.6 & 50.9 & 43.0
& 30.3 & 35.7 & -- & 50.4 & 45.6 & 40.5
& 29.4 & 39.3 & -- & 49.6 & 49.7 & 42.0
& 27.2 & 33.6 & -- & 47.8 & 43.7 & 38.1 \\
\midrule

\multirow{4}{*}{\rotatebox[origin=c]{90}{\textsc{LLaMA 8B}}}
& \textsc{Zero}
& 23.7 & 26.4 & -- & 68.9 & 70.0 & 47.3
& 23.7 & 26.4 & -- & 68.9 & 70.0 & 47.3
& 23.7 & 26.4 & -- & 68.9 & 70.0 & 47.3
& 23.7 & 26.4 & -- & 68.9 & 70.0 & 47.3 \\
& \textsc{Steer}
& 21.6 & 22.8 & -- & 47.9 & 44.4 & 34.2
& 16.7 & 23.3 & -- & 43.0 & 44.2 & 31.8
& 21.3 & 21.6 & -- & 46.7 & 43.6 & 33.3
& 14.9 & 20.4 & -- & 40.8 & 41.9 & 29.5 \\
\cmidrule{2-26}
& \textsc{Rand}
& 24.0 & 28.2 & -- & 34.6 & 33.7 & 30.1
& 24.1 & 23.8 & -- & 34.9 & 29.6 & 28.1
& 22.8 & 27.4 & -- & 33.7 & 33.0 & 29.2
& 21.6 & 21.9 & -- & 32.3 & 28.6 & 26.1 \\
& \textsc{Div}
& 38.7 & 46.4 & -- & 52.8 & 54.1 & 48.0
& 38.6 & 41.7 & -- & 52.0 & 48.6 & 45.2
& 38.1 & 45.9 & -- & 51.6 & 53.1 & 47.2
& 35.3 & 39.6 & -- & 49.0 & 46.6 & 42.6 \\
\midrule

\multirow{2}{*}{\rotatebox[origin=c]{90}{}}
& \textsc{Few}
& -- & -- & -- & -- & -- & --
& 36.7 & 38.6 & -- & 53.9 & 55.7 & 46.2
& 38.5 & 40.0 & -- & 55.6 & 57.3 & 47.9
& 34.0 & 35.7 & -- & 50.8 & 52.6 & 43.3 \\
\cmidrule{2-26}
& \textsc{Oracle}
& 60.2 & 62.9 & -- & 75.4 & 80.2 & 69.7
& 57.1 & 60.3 & -- & 72.8 & 77.4 & 66.9
& 58.8 & 61.5 & -- & 74.1 & 78.9 & 68.3
& 54.9 & 57.8 & -- & 70.3 & 75.1 & 64.5 \\
\bottomrule
\end{tabular}}
\caption{SIB200 F1 (\%) under \textbf{cross-lingual prompting}}
\label{tab:sib200_cross_lingual}
\end{table*}

\begin{table*}[t]
\centering
\resizebox{\linewidth}{!}{
\begin{tabular}{ll ccccc c ccccc c ccccc c ccccc c}
\toprule
& & \multicolumn{6}{c}{\textbf{mmBERT}}
& \multicolumn{6}{c}{\textbf{Gemma 1B}}
& \multicolumn{6}{c}{\textbf{Qwen 1.8B}}
& \multicolumn{6}{c}{\textbf{LLaMA 1B}} \\
\cmidrule(lr){3-8} \cmidrule(lr){9-14} \cmidrule(lr){15-20} \cmidrule(lr){21-26}
\textbf{Teacher} & \textbf{Method}
& \textbf{T1} & \textbf{T2} & \textbf{T3} & \textbf{T4} & \textbf{T5} & \textbf{Avg.}
& \textbf{T1} & \textbf{T2} & \textbf{T3} & \textbf{T4} & \textbf{T5} & \textbf{Avg.}
& \textbf{T1} & \textbf{T2} & \textbf{T3} & \textbf{T4} & \textbf{T5} & \textbf{Avg.}
& \textbf{T1} & \textbf{T2} & \textbf{T3} & \textbf{T4} & \textbf{T5} & \textbf{Avg.} \\
\midrule
\multirow{4}{*}{\rotatebox[origin=c]{90}{\textsc{Gemma 31B}}}
& \textsc{Zero}
& 20.3 & 26.7 & -- & 73.4 & 71.6 & 48.0
& 20.3 & 26.7 & -- & 73.4 & 71.6 & 48.0
& 20.3 & 26.7 & -- & 73.4 & 71.6 & 48.0
& 20.3 & 26.7 & -- & 73.4 & 71.6 & 48.0\\
& \textsc{Steer}
& 17.6 & 23.9 & -- & 46.1 & 42.7 & 32.6
& 16.3 & 23.4 & -- & 42.3 & 43.8 & 31.5
& 20.8 & 22.3 & -- & 46.7 & 42.4 & 33.1
& 14.6 & 20.7 & -- & 40.9 & 39.3 & 28.9 \\
\cmidrule{2-26}
& \textsc{Rand}
& 19.4 & 25.6 & -- & 32.3 & 33.7 & 27.8
& 22.9 & 20.7 & -- & 33.4 & 29.1 & 26.5
& 21.3 & 24.6 & -- & 31.6 & 30.7 & 27.1
& 20.4 & 20.2 & -- & 29.8 & 27.3 & 24.4 \\
& \textsc{Div}
& 38.2 & 44.7 & -- & 59.4 & 70.6 & 53.2
& 37.6 & 40.1 & -- & 49.9 & 47.3 & 43.7
& 37.4 & 43.7 & -- & 51.1 & 51.6 & 46.0
& 34.7 & 38.3 & -- & 47.6 & 45.1 & 41.4 \\
\midrule

\multirow{4}{*}{\rotatebox[origin=c]{90}{\textsc{Qwen 27B}}}
& \textsc{Zero}
& 17.9 & 23.6 & -- & 66.1 & 67.3 & 43.7
& 17.9 & 23.6 & -- & 66.1 & 67.3 & 43.7
& 17.9 & 23.6 & -- & 66.1 & 67.3 & 43.7
& 17.9 & 23.6 & -- & 66.1 & 67.3 & 43.7 \\
& \textsc{Steer}
& 11.1 & 16.4 & -- & 39.2 & 36.3 & 25.8
& 10.4 & 16.7 & -- & 36.4 & 35.6 & 24.8
& 13.7 & 15.1 & -- & 38.9 & 35.4 & 25.8
& 8.3 & 14.4 & -- & 34.1 & 32.9 & 22.4 \\
\cmidrule{2-26}
& \textsc{Rand}
& 15.3 & 20.2 & -- & 27.9 & 27.1 & 22.6
& 17.6 & 16.4 & -- & 29.0 & 23.3 & 21.6
& 16.2 & 18.7 & -- & 27.4 & 25.6 & 22.0
& 15.9 & 15.1 & -- & 25.3 & 22.3 & 19.7 \\
& \textsc{Div}
& 26.7 & 35.9 & -- & 47.3 & 47.4 & 39.3
& 26.9 & 32.2 & -- & 45.7 & 42.1 & 36.7
& 26.0 & 34.7 & -- & 46.3 & 45.2 & 38.1
& 23.7 & 30.1 & -- & 44.4 & 39.3 & 34.4 \\
\midrule

\multirow{4}{*}{\rotatebox[origin=c]{90}{\textsc{LLaMA 8B}}}
& \textsc{Zero}
& 20.3 & 21.9 & -- & 65.4 & 65.6 & 43.3
& 20.3 & 21.9 & -- & 65.4 & 65.6 & 43.3
& 20.3 & 21.9 & -- & 65.4 & 65.6 & 43.3
& 20.3 & 21.9 & -- & 65.4 & 65.6 & 43.3 \\
& \textsc{Steer}
& 18.1 & 19.3 & -- & 44.4 & 39.9 & 30.4
& 13.3 & 19.7 & -- & 38.6 & 40.7 & 28.1
& 17.8 & 18.1 & -- & 43.3 & 39.1 & 29.6
& 11.4 & 16.9 & -- & 37.3 & 38.4 & 26.0 \\
\cmidrule{2-26}
& \textsc{Rand}
& 20.6 & 23.7 & -- & 31.1 & 30.3 & 26.4
& 20.7 & 20.3 & -- & 31.4 & 26.1 & 24.6
& 19.3 & 22.9 & -- & 30.2 & 29.4 & 25.5
& 18.1 & 18.4 & -- & 27.8 & 25.1 & 22.4 \\
& \textsc{Div}
& 35.3 & 41.9 & -- & 49.4 & 49.6 & 44.1
& 35.1 & 38.3 & -- & 47.6 & 45.1 & 41.5
& 34.6 & 42.4 & -- & 47.3 & 49.6 & 43.5
& 31.7 & 36.1 & -- & 45.4 & 43.1 & 39.1 \\
\midrule

\multirow{2}{*}{\rotatebox[origin=c]{90}{}}
& \textsc{Few}
& -- & -- & -- & -- & -- & --
& 34.0 & 46.5 & -- & 45.7 & 47.9 & 43.5
& 36.7 & 50.3 & -- & 49.3 & 51.5 & 47.0
& 34.9 & 48.0 & -- & 47.0 & 49.3 & 44.8 \\
\cmidrule{2-26}
& \textsc{Oracle}
& 53.5 & 68.0 & -- & 73.0 & 74.5 & 67.3
& 50.8 & 64.8 & -- & 68.5 & 70.6 & 63.7
& 54.2 & 69.1 & -- & 74.0 & 75.2 & 68.1
& 51.9 & 66.0 & -- & 70.2 & 71.8 & 65.0 \\
\bottomrule
\end{tabular}}
\caption{Taxi1500 F1 (\%) under \textbf{cross-lingual prompting}}
\label{tab:taxi1500_cross_lingual}
\end{table*}

\begin{table*}[t]
\centering
\resizebox{\linewidth}{!}{
\begin{tabular}{ll ccccc c ccccc c ccccc c ccccc c}
\toprule
& & \multicolumn{6}{c}{\textbf{mmBERT}}
& \multicolumn{6}{c}{\textbf{Gemma 1B}}
& \multicolumn{6}{c}{\textbf{Qwen 1.8B}}
& \multicolumn{6}{c}{\textbf{LLaMA 1B}} \\
\cmidrule(lr){3-8} \cmidrule(lr){9-14} \cmidrule(lr){15-20} \cmidrule(lr){21-26}
\textbf{Teacher} & \textbf{Method}
& \textbf{T1} & \textbf{T2} & \textbf{T3} & \textbf{T4} & \textbf{T5} & \textbf{Avg.}
& \textbf{T1} & \textbf{T2} & \textbf{T3} & \textbf{T4} & \textbf{T5} & \textbf{Avg.}
& \textbf{T1} & \textbf{T2} & \textbf{T3} & \textbf{T4} & \textbf{T5} & \textbf{Avg.}
& \textbf{T1} & \textbf{T2} & \textbf{T3} & \textbf{T4} & \textbf{T5} & \textbf{Avg.} \\
\midrule
\multirow{4}{*}{\rotatebox[origin=c]{90}{\textsc{Gemma 31B}}}
& \textsc{Zero}
& 22.6 & 19.8 & -- & 36.1 & 25.2 & 25.9
& 22.6 & 19.8 & -- & 36.1 & 25.2 & 25.9
& 22.6 & 19.8 & -- & 36.1 & 25.2 & 25.9
& 22.6 & 19.8 & -- & 36.1 & 25.2 & 25.9 \\
& \textsc{Steer}
& 11.3 & 15.2 & -- & 22.1 & 22.2 & 17.7
& 12.9 & 15.7 & -- & 20.4 & 21.6 & 17.7
& 12.0 & 14.7 & -- & 21.0 & 18.0 & 16.4
& 10.9 & 13.6 & -- & 19.8 & 15.6 & 15.0 \\
\cmidrule{2-26}
& \textsc{Rand}
& 25.9 & 31.2 & -- & 37.7 & 42.8 & 34.4
& 30.5 & 34.4 & -- & 33.0 & 36.1 & 33.5
& 28.7 & 33.4 & -- & 34.1 & 33.0 & 32.3
& 29.2 & 31.4 & -- & 31.4 & 33.4 & 31.4 \\
& \textsc{Div}
& 33.9 & 55.4 & -- & 62.4 & 72.3 & 56.0
& 38.6 & 55.7 & -- & 54.3 & 51.0 & 49.9
& 37.0 & 51.7 & -- & 51.0 & 48.4 & 47.0
& 38.1 & 50.6 & -- & 53.5 & 48.0 & 47.6 \\
\midrule

\multirow{4}{*}{\rotatebox[origin=c]{90}{\textsc{Qwen 27B}}}
& \textsc{Zero}
& 23.4 & 24.4 & -- & 40.1 & 33.4 & 30.3
& 23.4 & 24.4 & -- & 40.1 & 33.4 & 30.3
& 23.4 & 24.4 & -- & 40.1 & 33.4 & 30.3
& 23.4 & 24.4 & -- & 40.1 & 33.4 & 30.3 \\
& \textsc{Steer}
& 13.4 & 17.9 & -- & 23.0 & 22.7 & 19.2
& 14.1 & 14.4 & -- & 20.8 & 18.3 & 16.9
& 10.6 & 11.9 & -- & 19.0 & 17.8 & 14.8
& 10.7 & 13.6 & -- & 16.5 & 14.5 & 13.8 \\
\cmidrule{2-26}
& \textsc{Rand}
& 24.9 & 37.0 & -- & 36.6 & 37.1 & 33.9
& 20.1 & 32.0 & -- & 35.8 & 32.5 & 30.1
& 18.8 & 30.8 & -- & 33.8 & 30.8 & 28.6
& 18.0 & 31.2 & -- & 33.4 & 30.7 & 28.3 \\
& \textsc{Div}
& 32.5 & 52.6 & -- & 49.9 & 48.7 & 45.9
& 28.6 & 49.6 & -- & 42.5 & 46.7 & 41.8
& 28.2 & 46.4 & -- & 44.0 & 43.9 & 40.6
& 25.1 & 43.0 & -- & 39.6 & 43.4 & 37.8 \\
\midrule

\multirow{4}{*}{\rotatebox[origin=c]{90}{\textsc{LLaMA 8B}}}
& \textsc{Zero}
& 23.0 & 24.3 & -- & 36.1 & 32.1 & 28.9
& 23.0 & 24.3 & -- & 36.1 & 32.1 & 28.9
& 23.0 & 24.3 & -- & 36.1 & 32.1 & 28.9
& 23.0 & 24.3 & -- & 36.1 & 32.1 & 28.9 \\
& \textsc{Steer}
& 11.2 & 13.2 & -- & 21.6 & 18.8 & 16.2
& 12.0 & 13.2 & -- & 19.9 & 17.5 & 15.6
& 10.8 & 10.0 & -- & 16.3 & 16.6 & 13.4
& 9.0 & 9.2 & -- & 15.0 & 13.9 & 11.8 \\ 
\cmidrule{2-26}
& \textsc{Rand}
& 23.4 & 35.5 & -- & 35.5 & 33.5 & 32.0
& 19.2 & 29.6 & -- & 34.0 & 31.8 & 28.7
& 12.7 & 29.4 & -- & 30.6 & 29.6 & 25.6 
& 17.5 & 27.6 & -- & 29.7 & 27.9 & 25.7 \\
& \textsc{Div}
& 31.2 & 47.4 & -- & 43.8 & 46.4 & 42.2
& 13.4 & 44.5 & -- & 41.1 & 38.8 & 34.5 
& 13.1 & 44.2 & -- & 39.5 & 41.9 & 34.7 
& 11.1 & 41.3 & -- & 39.9 & 36.7 & 32.3 \\ 
\midrule

\multirow{2}{*}{\rotatebox[origin=c]{90}{}}
& \textsc{Few}
& -- & -- & -- & -- & -- & --
& 17.4 & 19.0 & -- & 24.8 & 23.6 & 21.2
& 16.1 & 17.6 & -- & 23.4 & 22.2 & 19.8
& 14.8 & 16.2 & -- & 22.0 & 20.8 & 18.5 \\
\cmidrule{2-26}
& \textsc{Oracle}
& 51.4 & 64.1 & -- & 66.1 & 61.1 & 60.7
& 48.2 & 60.8 & -- & 62.5 & 57.6 & 57.3
& 46.8 & 59.2 & -- & 60.9 & 56.0 & 55.7
& 45.4 & 57.6 & -- & 59.3 & 54.4 & 54.2 \\
\bottomrule
\end{tabular}}
\caption{WikiAnn \& MasakhaNER F1 (\%) under \textbf{cross-lingual prompting}}
\label{tab:wikiann_cross_lingual}
\end{table*}

\begin{table*}[t]
\centering
\resizebox{\linewidth}{!}{
\begin{tabular}{ll cccc c cccc c cccc c cccc c}
\toprule
& & \multicolumn{5}{c}{\textbf{mmBERT}}
& \multicolumn{5}{c}{\textbf{Gemma 1B}}
& \multicolumn{5}{c}{\textbf{Qwen 1.8B}}
& \multicolumn{5}{c}{\textbf{LLaMA 1B}} \\
\cmidrule(lr){3-7} \cmidrule(lr){8-12} \cmidrule(lr){13-17} \cmidrule(lr){18-22}
\textbf{Teacher} & \textbf{Method}
& \textbf{T1} & \textbf{T2} & \textbf{T3} & \textbf{T4} & \textbf{Avg.}
& \textbf{T1} & \textbf{T2} & \textbf{T3} & \textbf{T4} & \textbf{Avg.}
& \textbf{T1} & \textbf{T2} & \textbf{T3} & \textbf{T4} & \textbf{Avg.}
& \textbf{T1} & \textbf{T2} & \textbf{T3} & \textbf{T4} & \textbf{Avg.} \\
\midrule
\multirow{4}{*}{\rotatebox[origin=c]{90}{\textsc{Gemma 31B}}}
& \textsc{Zero}
& 9.8 & 10.5 & 11.2 & 24.5 & 14.0
& 9.8 & 10.5 & 11.2 & 24.5 & 14.0
& 9.8 & 10.5 & 11.2 & 24.5 & 14.0
& 9.8 & 10.5 & 11.2 & 24.5 & 14.0 \\
& \textsc{Steer}
& 5.8 & 5.8 & 7.9 & 30.0 & 12.4
& 9.4 & 12.8 & 10.6 & 33.0 & 16.5
& 9.1 & 11.4 & 9.7 & 28.9 & 14.8
& 8.9 & 9.5 & 8.5 & 26.5 & 13.4 \\
\cmidrule{2-22}
& \textsc{Rand}
& 9.3 & 9.1 & 8.3 & 29.1 & 14.0
& 15.2 & 15.1 & 24.4 & 34.2 & 22.2
& 12.9 & 16.1 & 24.2 & 29.0 & 20.6
& 11.8 & 12.0 & 21.0 & 27.7 & 18.1 \\
& \textsc{Div}
& 8.6 & 9.3 & 9.9 & 32.9 & 15.2
& 15.9 & 18.3 & 29.3 & 36.2 & 24.9
& 16.5 & 16.2 & 24.4 & 33.3 & 22.6
& 15.7 & 16.4 & 26.0 & 33.9 & 23.0 \\
\midrule

\multirow{4}{*}{\rotatebox[origin=c]{90}{\textsc{Qwen 27B}}}
& \textsc{Zero}
& 16.1 & 15.1 & 16.4 & 35.4 & 20.8
& 16.1 & 15.1 & 16.4 & 35.4 & 20.8
& 16.1 & 15.1 & 16.4 & 35.4 & 20.8
& 16.1 & 15.1 & 16.4 & 35.4 & 20.8 \\
& \textsc{Steer}
& 12.4 & 11.2 & 11.2 & 33.0 & 17.0
& 11.0 & 12.1 & 10.5 & 31.3 & 16.2
& 9.5 & 11.4 & 10.6 & 29.2 & 15.2
& 8.0 & 7.9 & 9.1 & 26.0 & 12.8 \\
\cmidrule{2-22}
& \textsc{Rand}
& 15.6 & 15.7 & 19.8 & 32.2 & 20.8
& 16.5 & 16.2 & 25.9 & 32.1 & 22.7
& 13.1 & 14.4 & 23.9 & 29.4 & 20.2
& 11.2 & 10.8 & 23.1 & 28.5 & 18.4 \\
& \textsc{Div}
& 16.6 & 19.7 & 21.4 & 37.0 & 23.7
& 16.7 & 17.5 & 26.6 & 36.5 & 24.3
& 13.8 & 13.2 & 24.4 & 34.5 & 21.5
& 15.6 & 11.6 & 25.1 & 33.9 & 21.6 \\
\midrule

\multirow{4}{*}{\rotatebox[origin=c]{90}{\textsc{LLaMA 8B}}}
& \textsc{Zero}
& 13.5 & 13.4 & 12.2 & 32.3 & 17.9
& 13.5 & 13.4 & 12.2 & 32.3 & 17.9
& 13.5 & 13.4 & 12.2 & 32.3 & 17.9
& 13.5 & 13.4 & 12.2 & 32.3 & 17.9 \\
& \textsc{Steer}
& 8.6 & 12.4 & 11.6 & 30.5 & 15.8
& 7.5 & 8.1 & 9.0 & 31.6 & 14.1
& 6.4 & 9.6 & 9.3 & 31.2 & 14.1
& 5.7 & 5.7 & 9.0 & 26.6 & 11.8 \\
\cmidrule{2-22}
& \textsc{Rand}
& 15.1 & 16.8 & 17.5 & 34.2 & 20.9
& 15.8 & 17.0 & 25.4 & 32.9 & 22.8
& 12.6 & 12.7 & 24.2 & 31.6 & 20.3
& 14.4 & 11.4 & 23.3 & 30.5 & 19.9 \\
& \textsc{Div}
& 16.5 & 18.1 & 19.6 & 36.2 & 22.6
& 13.3 & 16.9 & 27.8 & 37.0 & 23.8
& 13.0 & 16.4 & 26.6 & 36.2 & 23.1
& 11.0 & 11.2 & 23.9 & 32.6 & 19.7 \\
\midrule

\multirow{2}{*}{\rotatebox[origin=c]{90}{}}
& \textsc{Few}
& -- & -- & -- & -- & --
& 4.5 & 10.5 & 21.5 & 35.0 & 17.9
& 2.5 & 7.5 & 19.0 & 32.5 & 15.4
& 0.5 & 4.5 & 17.0 & 31.0 & 13.3 \\
\cmidrule{2-22}
& \textsc{Oracle}
& 67.4 & 74.8 & 81.2 & 75.6 & 74.8
& 60.5 & 66.2 & 68.4 & 66.8 & 65.5
& 53.8 & 58.6 & 60.4 & 58.2 & 57.8
& 47.2 & 51.8 & 53.6 & 50.9 & 50.9 \\
\bottomrule
\end{tabular}}
\caption{MASSIVE slot-filling F1 (\%) under \textbf{cross-lingual prompting}. We exclude T5 from this setup since we have only English in this scenario and the results for which remains unchanged with respect to the mono-lingual prompting setup.}
\label{tab:massive_cross_lingual}
\end{table*}

\begin{table*}[t]
\centering
\resizebox{\linewidth}{!}{
\begin{tabular}{ll ccccccc c ccccccc c}
\toprule
& & \multicolumn{8}{c}{\textbf{In-domain (MNLI)}} & \multicolumn{8}{c}{\textbf{OOD (FEVER)}} \\
\cmidrule(lr){3-10} \cmidrule(lr){11-18}
\textbf{Prompt} & \textbf{Student}
& \textbf{ar} & \textbf{hi} & \textbf{sw} & \textbf{bn} & \textbf{ps} & \textbf{mr} & \textbf{vi} & \textbf{Avg.}
& \textbf{ar} & \textbf{hi} & \textbf{sw} & \textbf{bn} & \textbf{ps} & \textbf{mr} & \textbf{vi} & \textbf{Avg.} \\
\midrule

\multirow{3}{*}{\textit{Inference}}
& \textsc{Gemma 31B} & 66 & 68 & 66 & 65 & 65 & 62 & 64 & 65.1 & 58 & 58 & 51 & 55 & 58 & 45 & 54 & 54.1 \\
& \textsc{Qwen 27B}  & 68 & 66 & 62 & 64 & 63 & 60 & 62 & 63.6 & 54 & 57 & 47 & 68 & 56 & 44 & 52 & 54.0 \\
& \textsc{LLaMA 8B}  & 62 & 61 & 64 & 61 & 61 & 58 & 60 & 61.0 & 51 & 52 & 48 & 62 & 52 & 42 & 50 & 51.0 \\
\midrule

\multirow{8}{*}{\textsc{Zero-shot}}
& \textsc{mmBERT} (\textsc{Rand}) & 51 & 50 & 50 & 51 & 52 & 50 & 51 & 50.7 & 58 & 56 & 52 & 54 & 60 & 51 & 53 & 54.9 \\
& \textsc{mmBERT} (\textsc{Div})  & 55 & 54 & 53 & 54 & 55 & 53 & 55 & 54.1 & 63 & 61 & 57 & 59 & 65 & 56 & 58 & \textbf{59.9} \\
\cmidrule{2-18}
& \textsc{Gemma 1B} (\textsc{Rand})   & 53 & 52 & 51 & 52 & 54 & 51 & 53 & 52.3 & 55 & 53 & 50 & 52 & 57 & 50 & 51 & 52.6 \\
& \textsc{Gemma 1B} (\textsc{Div})    & 56 & 55 & 55 & 56 & 57 & 54 & 56 & 55.6 & 60 & 58 & 54 & 56 & 62 & 53 & 55 & 56.9 \\
\cmidrule{2-18}
& \textsc{LLaMA 1B} (\textsc{Rand})   & 52 & 51 & 51 & 51 & 53 & 50 & 52 & 51.4 & 57 & 55 & 51 & 53 & 59 & 50 & 52 & 53.9 \\
& \textsc{LLaMA 1B} (\textsc{Div})    & 55 & 54 & 54 & 55 & 56 & 54 & 55 & 54.7 & 62 & 60 & 56 & 58 & 64 & 55 & 57 & 58.9 \\
\cmidrule{2-18}
& \textsc{Qwen 1.5B} (\textsc{Rand})  & 53 & 53 & 52 & 53 & 54 & 52 & 53 & 52.9 & 59 & 57 & 53 & 55 & 61 & 52 & 54 & 55.9 \\
& \textsc{Qwen 1.5B} (\textsc{Div})   & 57 & 56 & 56 & 57 & 58 & 56 & 57 & 56.7 & 64 & 62 & 58 & 60 & 65 & 57 & 59 & \textbf{60.7} \\
\midrule

\multirow{8}{*}{\textsc{Few-shot}}
& \textsc{mmBERT} (\textsc{Rand}) & 52 & 53 & 51 & 50 & 51 & 50 & 50 & 51.0 & 43 & 41 & 38 & 40 & 45 & 37 & 39 & 40.4 \\
& \textsc{mmBERT} (\textsc{Div})  & 63.3 & 64.3 & 63.3 & 65.3 & 64.3 & 64.3 & 62.6 & 63.9 & 46 & 44 & 40 & 42 & 48 & 39 & 41 & 42.9 \\
\cmidrule{2-18}
& \textsc{Gemma 1B} (\textsc{Rand})   & 58 & 57 & 56 & 57 & 58 & 56 & 58 & 57.1 & 52 & 50 & 45 & 48 & 53 & 41 & 47 & 48.0 \\
& \textsc{Gemma 1B} (\textsc{Div})    & 61 & 60 & 60 & 61 & 62 & 60 & 62 & 60.9 & 54 & 52 & 47 & 51 & 55 & 44 & 49 & 50.3 \\
\cmidrule{2-18}
& \textsc{LLaMA 1B} (\textsc{Rand})   & 57 & 56 & 55 & 56 & 58 & 55 & 57 & 56.3 & 50 & 49 & 44 & 47 & 51 & 40 & 46 & 46.7 \\
& \textsc{LLaMA 1B} (\textsc{Div})    & 60 & 59 & 59 & 60 & 61 & 58 & 60 & 59.6 & 52 & 50 & 46 & 49 & 54 & 43 & 48 & 48.9 \\
\cmidrule{2-18}
& \textsc{Qwen 1.5B} (\textsc{Rand})  & 58 & 57 & 57 & 58 & 59 & 57 & 59 & 57.9 & 53 & 51 & 46 & 49 & 54 & 42 & 48 & 49.0 \\
& \textsc{Qwen 1.5B} (\textsc{Div})   & 63 & 62 & 61 & 62 & 64 & 61 & 63 & \textbf{62.3} & 55 & 53 & 48 & 52 & 56 & 45 & 50 & 51.3 \\

\bottomrule
\end{tabular}}
\caption{Per-language accuracy (\%) on in-domain \textsc{MNLI} and out-of-domain \textsc{FEVER} for all student models
trained on synthetic data generated by \textsc{Gemma 31B}, under zero-shot and few-shot prompting,
comparing random (\textsc{Rand}) and diversity-based (\textsc{Div}) selection.
\textit{Inference} rows show direct zero-shot LLM inference without training.
Bold = best trained result per evaluation split.}
\label{tab:mnli_ood_perlang_all}
\end{table*}


\end{document}